\pdfoutput=1
\documentclass[]{style}

\usepackage{graphicx}
\usepackage{float}
\usepackage{amsmath}
\usepackage{amsfonts}
\usepackage{amssymb}
\usepackage{multirow}
\usepackage{colortbl}
\usepackage{threeparttable}
\usepackage{booktabs}
\usepackage{adjustbox}
\usepackage[misc]{ifsym}
\usepackage{xcolor}
\usepackage{makecell}
\usepackage{pifont}
\usepackage{xspace}
\usepackage{url}
\renewcommand{\arraystretch}{1.1}

\newcommand{\figNarrow}{0.65\textwidth}  
\newcommand{\figWide}{0.98\textwidth}    
\newcommand{\figMethod}{0.92\textwidth}
\newcommand{\fitwidth}[1]{\begin{adjustbox}{max width=\textwidth,center}#1\end{adjustbox}}
\newcommand{\fullwidthtab}[1]{\begin{adjustbox}{width=\textwidth,center}#1\end{adjustbox}}


\renewcommand{\emph}[1]{\textit{#1}}

\makeatletter
\DeclareRobustCommand\onedot{\futurelet\@let@token\@onedot}
\def\@onedot{\ifx\@let@token.\else.\null\fi\xspace}

\makeatother

\newcommand{\papertitle}{Grasp Any Region v2}

\title{
  \papertitle{}: Generalist Multimodal Region Experts at Scale
}

\author[]{Yuhao Wang, Haobo Yuan, Haochen Wang, Yueyi Sun, Yunhai Tong, Lu Qi, Zhaoxiang Zhang, Ming-Hsuan Yang, Jason Li}

\abstract{Multimodal large language models (MLLMs) describe whole images well but remain unreliable about specific regions, especially in cluttered scenes or across interacting objects. 
Our conference work, Grasp Any Region (GAR), enables region-level captioning and reasoning via RoI-aligned feature replay. However, its training data contains noisy captions, while the model requires custom vision modules and suffers from catastrophic forgetting of general skills. 
In this paper, we address these limitations in two steps. 
First, we present \textbf{GAR-v2}, a dedicated expert for mask-based region understanding.
We train it on a 2M regional dataset built by filtering mislabeled or out-of-mask captions and expanding multi-region reasoning data.
Then, to avoid custom vision modules and catastrophic forgetting, we distill GAR-v2 into an original general-purpose MLLM, \textbf{GAR-Lite}, via privileged dual-teacher on-policy distillation.
GAR-Lite generates responses from boxes and optional crops alone. Frozen GAR-v2 supervises its regional outputs with masks and RoI features, and the original MLLM supervises general prompts.
On GAR-Bench, GAR-v2-9B achieves 75.0\% on both VQA and captioning, outperforming GAR-8B by 15.1\% and 8.3\%, respectively.
Across 11 general benchmarks, GAR-Lite-9B reaches 81.4\%, close to its Qwen3.5-9B backbone at 81.7\%, while improving by 12.4\% to 21.7\% on four region benchmarks to closely match its GAR-v2-9B teacher.
Together, GAR-v2 and GAR-Lite offer a practical path to region-level understanding that is both accurate and general.
Code, models, and demo are available at \url{https://msalab-pku.github.io/projects/Grasp-Any-Region-v2/index.html}.
}

\begin{document}
\maketitle

\section{Introduction}
\label{sec:intro}

\begin{figure}[!t]
    \centering
    \includegraphics[width=\figWide]{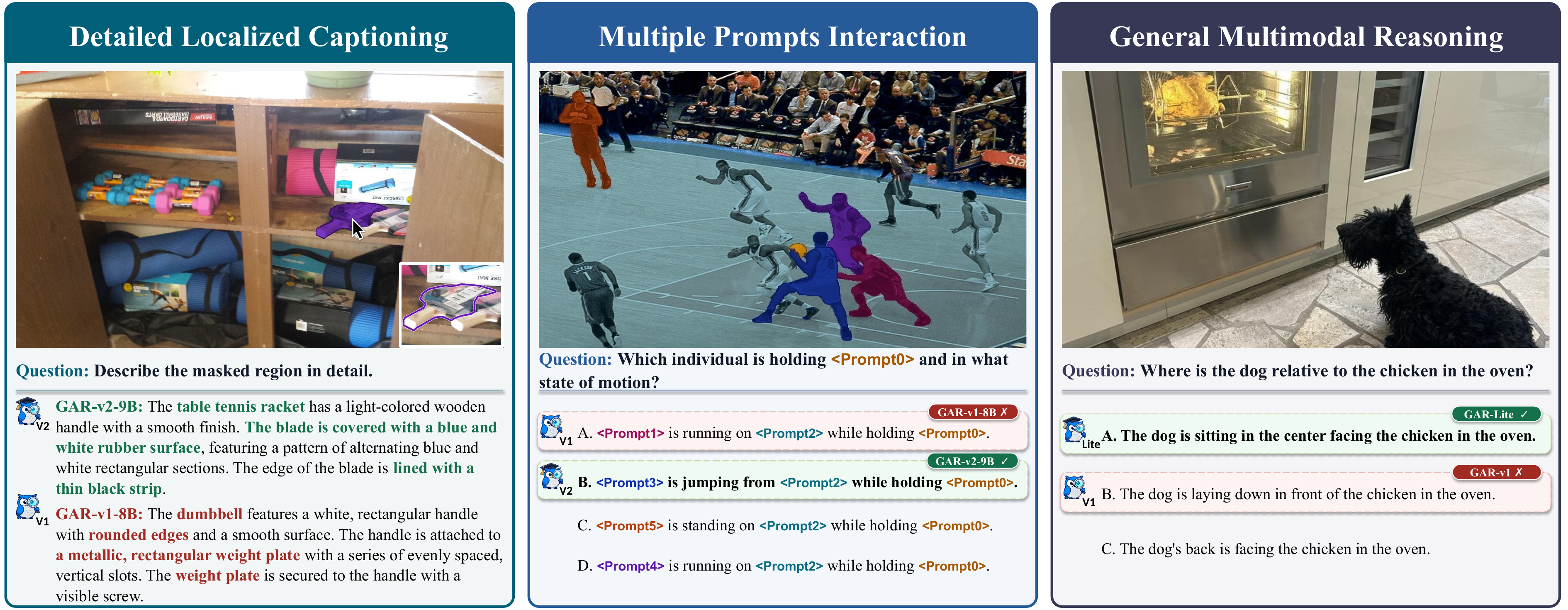}
    \caption{
    \textbf{Qualitative comparison among GAR-v1, GAR-v2, and GAR-Lite.}
    (a) Detailed localized captioning, where GAR-v2 substantially reduces category misidentification and mask-external leakage.
    (b) Multiple prompts interaction across complex scenes.
    (c) General multimodal reasoning, where GAR-Lite keeps the general ability of its base model, whereas region-specialized models trained with full fine-tuning lose it (see Tab.~\ref{tab:general} for same-backbone quantitative comparisons).
    }
    \label{fig:teaser}
\end{figure}

Multimodal Large Language Models (MLLMs)~\cite{liu2023llava,li2024llavaov,bai2025qwen25vl,zhu2025internvl3,qwen2026qwen35,gpt4o,o3,gemini-2.5-pro,wang2025ross,wang2025ross3d} describe whole images and answer general questions about them with remarkable fluency.
Real scenes, however, are dense and compositional~\cite{krishna2017visual,yuan2024osprey,lian2025describe,li2025denseworld,wang2026vgr,wang2026traceable,zhang2026generalized,zhang2026cyclegrpo}: users need to inspect small or cluttered targets, describe their attributes precisely, and reason about how several entities interact.
Region-level MLLMs~\cite{chen2023shikra,you2023ferret,zhang2024gpt4roi,yuan2024osprey,rasheed2024glamm,lian2025describe,lin2025perceive,yuan2025pixelrefer} address this need by accepting boxes or masks as prompts.
Yet balancing fine-grained local details with broader scene context remains challenging. Pooled region features often lose fine-grained attributes. Crop-based models, in contrast, process each region in isolation and overlook crucial surrounding cues.

\begin{figure}[!t]
    \centering
    \includegraphics[width=\figNarrow]{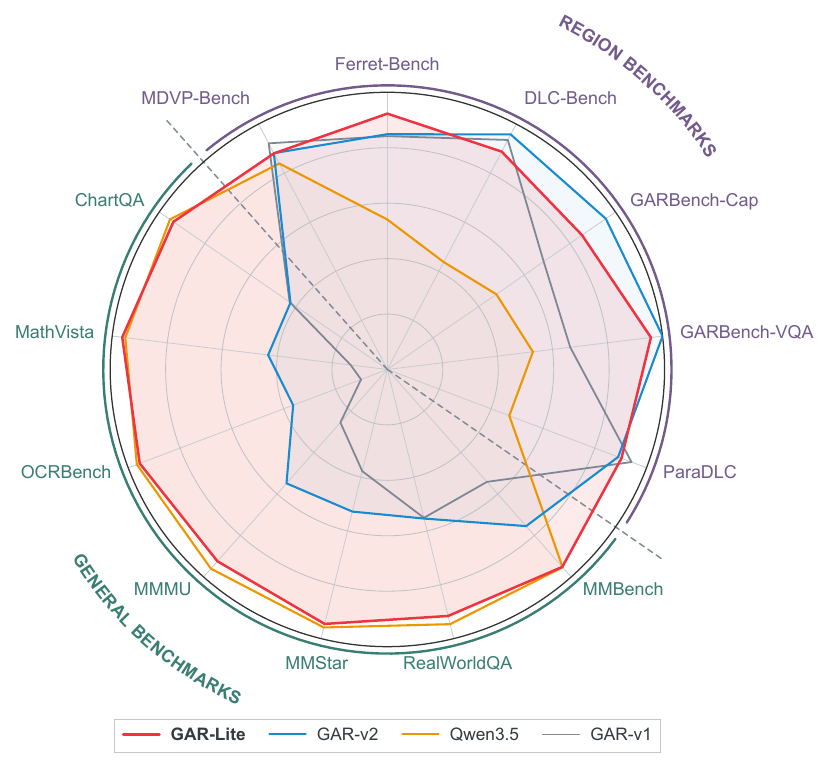}
    \caption{
    \textbf{Overall performance comparison across regional and general multimodal benchmarks.}
    \textbf{GAR-v2} substantially strengthens the specialized regional expert (right hemisphere), while \textbf{GAR-Lite} transfers these regional capabilities to an original Qwen3.5 backbone and largely retains general multimodal performance (left hemisphere).
    }
    \label{fig:radar}
\end{figure}

Our conference work, Grasp Any Region (GAR, referred to as GAR-v1)~\cite{wang2026gar}, tackled this trade-off with mask prompt encoding and RoI-aligned feature replay.
By encoding the full uncropped image once and replaying RoI-aligned features for each prompted region, GAR-v1 preserves surrounding scene context alongside high-resolution local details.
This unified design supports three core capabilities: precise single-region perception grounded in global context, interaction modeling across multiple visual prompts, and compositional free-form reasoning.
We also built GAR-Bench to evaluate both single-region comprehension and multi-region relational reasoning.
On this benchmark, GAR-v1 outperformed prior region experts and even large proprietary MLLMs.

However, two obstacles remain before such capabilities are broadly useful, and they motivate this extension.
\emph{The supervision is noisy.} Large regional caption corpora such as Describe-Anything-1.5M (DAM)~\cite{lian2025describe} and our Fine-Grained Dataset-456K~\cite{wang2026gar} are synthesized by MLLMs. Many captions name the wrong object when the mask is small or occluded, or describe things outside the mask, such as calling a table-tennis racket a neighboring dumbbell (Fig.~\ref{fig:teaser}a). Reasoning about interactions among many entities (Fig.~\ref{fig:teaser}b) is also thinly covered.
\emph{Region experts are hard to deploy, and training them erodes general skills.} 
Dedicated mask encoders and feature replay change the standard vision--language pathway, so region experts cannot be served by standard inference engines.
Fine-tuning a general MLLM on region data, whether regions are given as masks or as boxes, causes severe catastrophic forgetting and lowers its average score on 11 general benchmarks by 8.6 to 26.6 points, with the largest losses on OCR, charts, and mathematics (Figs.~\ref{fig:radar} and~\ref{fig:teaser}c).

We address these two obstacles in sequence.
First, we build a stronger region expert, \textbf{GAR-v2}, on Qwen3.5 backbones~\cite{qwen2026qwen35} with the same GAR-v1 architecture.
Instead of re-captioning large corpora from scratch, we purify existing captions through \emph{Multi-View Caption Filtering} and expand multi-region reasoning supervision.
Next, to avoid custom vision modules and catastrophic forgetting, we distill GAR-v2 into an original general-purpose MLLM, \textbf{GAR-Lite}, via \emph{privileged dual-teacher on-policy distillation}.
During training, the student takes only native box coordinates and optional crops to generate its own responses.
Frozen GAR-v2 corrects its regional outputs token by token with masks and RoI features, and the frozen base model anchors general prompts.
A diagnostic study on zero-shot Qwen3.5 further guides the student's input design.
When target categories are given in the prompt, bbox-only inputs score nearly as well as crops, so box-prompted models are limited mainly by target recognition rather than description.

A preliminary version of this work appeared at ICLR 2026~\cite{wang2026gar}, and Sec.~\ref{sec:gar} briefly summarizes its architecture, data, and benchmark.
Compared with GAR-v1, our main extensions and contributions are three-fold:
\begin{itemize}
\item \textbf{Multi-View Caption Filtering and GAR-v2.} We use Qwen3.5-27B with the full image, tight crop, and binary mask to check category correctness and mask faithfulness without rewriting captions, removing 40.8\% of DAM and 34.1\% of Fine-Grained Dataset-456K. We combine the cleaned captions with VCR~\cite{zellers2019vcr} and Osprey~\cite{yuan2024osprey} reasoning data to train GAR-v2 at 2B, 4B, and 9B scales (Sec.~\ref{sec:gar_v2}).
\item \textbf{Privileged dual-teacher on-policy distillation (GAR-Lite).} We introduce a task-asymmetric input protocol with bbox-only and bbox$+$crop views. Our two-stage training combines an optional lightweight cold start with dual-teacher on-policy distillation to transfer mask-based region skills into an original MLLM (Secs.~\ref{sec:asymmetric_input} and~\ref{sec:distill}).
\item \textbf{A systematic study of capability transfer.} We quantify catastrophic forgetting under region fine-tuning and diagnose the input bottlenecks of box-prompted MLLMs. Under a fixed prompt budget, we compare supervised fine-tuning (SFT), LoRA, offline distillation, and on-policy distillation, and benchmark vLLM serving efficiency for both models (Secs.~\ref{sec:infra} and~\ref{sec:ablation}).
\end{itemize}

Empirically, as shown in Fig.~\ref{fig:radar}, \textbf{GAR-v2} substantially outperforms Qwen3.5 and GAR-v1~\cite{wang2026gar} on GAR-Bench and maintains strong performance across DLC-Bench~\cite{lian2025describe}, ParaDLC~\cite{sun2026perceptiondlm}, Ferret-Bench~\cite{you2023ferret}, and MDVP-Bench~\cite{lin2025draw}.
It reaches 75.0\% on both GAR-Bench-VQA and GAR-Bench-Cap, further surpassing DAM~\cite{lian2025describe}, PixelRefer~\cite{yuan2025pixelrefer}, and Gemini-2.5-Pro~\cite{gemini-2.5-pro} on GAR-Bench-VQA.
Meanwhile, \textbf{GAR-Lite} closely matches GAR-v2 across all six region benchmarks, even surpassing it on DLC-Bench and MDVP-Bench at 9B, while preserving nearly the same general abilities as the original Qwen3.5 across 11 general benchmarks~\cite{liu2023mmbench,chen2024mmstar,yue2024mmmu,liu2023ocrbench,kembhavi2016ai2d,masry2022chartqa,mathew2021docvqa,guan2024hallusionbench,li2023pope,lu2023mathvista,xai2024realworldqa}.
We hope our models and distillation recipe inspire future research toward unified general-purpose MLLMs with strong region-level visual understanding.

\section{Related Work}
\label{sec:related_work}

\noindent\textbf{Multimodal Large Language Models and Region-Level Understanding.}
Typical MLLMs~\cite{liu2023llava,li2024llavaov,bai2025qwen25vl,zhu2025internvl3} project visual features from pre-trained visual encoders into LLMs to understand multimodal content.
Recent foundation models, such as Qwen3.5~\cite{qwen2026qwen35}, further advance native multimodal understanding, providing a stronger basis for task-specific adaptation.
However, general visual understanding does not necessarily translate into precise comprehension of user-specified regions.
Previous region-level methods utilize visual markers~\cite{yang2023setofmask}, bounding boxes~\cite{zhang2024gpt4roi,chen2023shikra,you2023ferret}, or segmentation masks~\cite{yuan2024osprey,rasheed2024glamm} to specify regions of interest.
DAM~\cite{lian2025describe} emphasizes detailed localized captioning through focal prompts and a localized vision backbone, while PAM~\cite{lin2025perceive} integrates segmentation features with LLMs for diverse region-specific outputs.
PixelRefer~\cite{yuan2025pixelrefer} introduces a scale-adaptive object tokenizer alongside an object-only variant (PixelRefer-Lite) that prunes global visual tokens via a custom infusion module.
Our conference version, GAR~\cite{wang2026gar}, leverages RoI-aligned feature replay to retain local details and global context for multi-region comprehension.
More recently, SAMTok~\cite{zhou2026samtok} represents masks as discrete language tokens, while CycleGRPO~\cite{zhang2026cyclegrpo,zhang2026generalized} and PixVL~\cite{xiao2026pixvl} explore mask--text consistency for jointly improving region understanding and localization.
PerceptionDLM~\cite{sun2026perceptiondlm} instead exploits diffusion-based decoding for parallel multi-region captioning, highlighting the importance of inference efficiency.
Building on GAR, GAR-v2 develops a stronger region-specialized expert based on native-resolution Qwen3.5 and further studies how its regional comprehension transfers to original general-purpose MLLMs.

\noindent\textbf{Image and Region Caption Datasets.}
Image-level caption datasets, such as COCO~\cite{lin2014microsoft}, provide supervision for holistic scene descriptions, while Visual Genome~\cite{krishna2017visual} supplies dense region descriptions, attributes, and relationships.
These resources establish the foundation for localized understanding, but image-level captions do not specify individual regions, and regional annotations vary in descriptive detail and contextual coverage.
Recent works scale regional caption supervision across images and videos via automated, semi-supervised, and multi-granularity synthesis pipelines~\cite{guo2024regiongpt,lian2025describe,lin2025perceive,liu2026motionatlas}.
Other studies further emphasize distinctive descriptions as well as spatial and relational grounding~\cite{lim2025ureca,li2025denseworld}, yet automated generation still leaves category errors and out-of-mask leakage in large corpora.
Following this direction, we apply Multi-View Caption Filtering to verify category correctness and mask-boundary faithfulness on existing regional caption corpora for training GAR-v2.

\noindent\textbf{On-Policy Distillation.}
Knowledge distillation transfers a teacher's capabilities to a student, but training on fixed reference or teacher-generated responses can mismatch the student's generation distribution.
Generalized Knowledge Distillation~\cite{agarwal2024gkd} addresses this issue by querying the teacher on student-generated sequences, allowing supervision to follow the student's own trajectories.
Multi-teacher on-policy distillation~\cite{xiaomi2026mimov2flash,ma2026mopd} extends this paradigm to capability integration by consolidating domain-specialized teachers into a shared student.
Recent multi-teacher studies further reduce cross-task interference and improve capability integration by balancing update directions, optimization budgets, parameter subspaces, initialization, and loss weighting~\cite{chen2026camopd,gao2026openmopd,liu2026pmopd,kim2026immopd,zhu2026gradients}.
In multimodal reasoning, recent works also extend on-policy distillation with heterogeneous teacher arbitration and stronger perceptual supervision~\cite{yin2026hopd,liu2026sopd}.
Closely related to regional knowledge transfer, Vision-OPD~\cite{yuan2026visionopd} distills a model's crop-conditioned perception into its full-image policy, while PVD~\cite{huang2026pvd} introduces a progressive transition between these input views.
Both methods transfer between input views of the \emph{same} model.
Our setting is closer to learning using privileged information~\cite{vapnik2009new,lopezpaz2016unifying}.
Here, the teacher is an architecturally modified model conditioned on pixel masks and RoI features that are unavailable at test time, whereas the student operates on less informative bounding-box coordinates and optional crops.
We combine this privileged region teacher with a frozen copy of the student's base model in a two-stage, task-asymmetric dual-teacher on-policy distillation (OPD) framework, gaining region skills while anchoring general capabilities.
Because the teacher scores student tokens directly, both models must share a tokenizer, a condition satisfied by GAR-v2 and Qwen3.5 by construction.

\section{Grasp Any Region (GAR)}
\label{sec:gar}

\begin{figure}[!t]
    \centering
    \includegraphics[width=\figMethod]{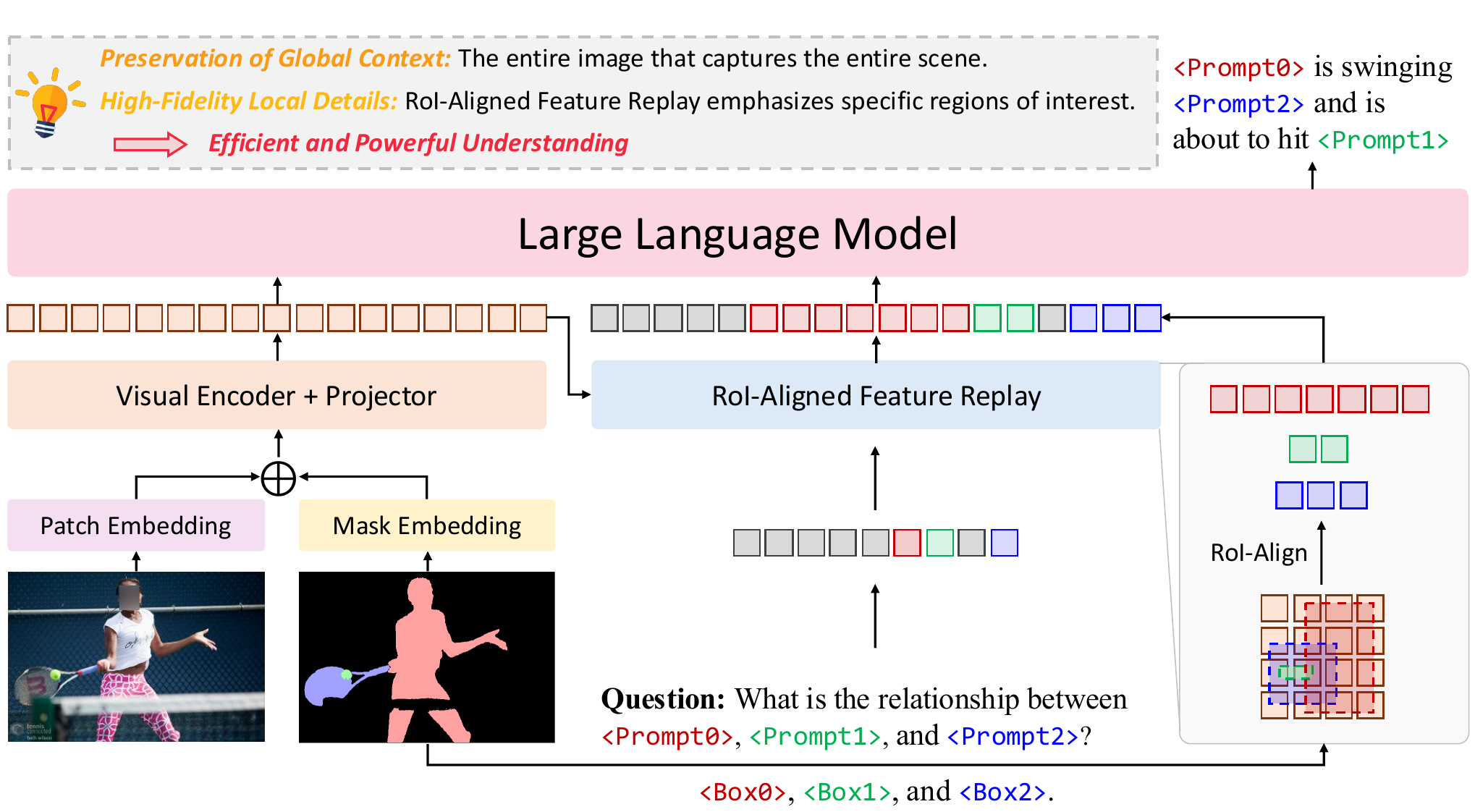}
    \caption{
    \textbf{Illustration of our GAR.}
    It leverages a single-pass visual encoder to create a holistic feature map of the entire scene, thus preserving global context.
    Simultaneously, an ``RoI-Aligned Feature Replay'' mechanism extracts high-fidelity features for specific objects of interest.
    Both the global context features and the detailed local features are then fed into an LLM to accurately infer complex relationships and interactions between multiple objects within the image.
    }
    \label{fig:gar_v1_method}
\end{figure}

Comprehensive region-level understanding requires the model to capture fine-grained local details while preserving the surrounding global context.
Grasp Any Region (GAR, referred to as GAR-v1 in this paper)~\cite{wang2026gar} addresses this problem by combining mask prompt encoding with context-aware RoI-aligned feature replay.
Given an image and user-specified region masks, the model describes individual targets, interprets them within the broader scene, and reasons about relationships across multiple regions.
In this section, we briefly review the task formulation, model architecture, data pipeline, evaluation benchmark, and remaining challenges of GAR-v1.

\subsection{Task Formulation and Architecture}
\label{sec:revisit_gar}

\noindent\textbf{Task Formulation.}
Given an image $\mathbf{I}\in\mathbb{R}^{H\times W\times 3}$, a set of $N$ binary region masks $\mathcal{M}=\{\mathbf{M}_i\}_{i=1}^{N}$, where $\mathbf{M}_i\in\{0,1\}^{H\times W}$, and a text instruction $T$, GAR-v1 generates a text response $R$:
\begin{equation}
    R = \operatorname{GAR}_{\mathrm{v1}}(\mathbf{I},\mathcal{M},T).
    \label{eq:gar_v1_task}
\end{equation}
Depending on the instruction $T$, the response $R$ may describe fine-grained attributes of a single mask $\mathbf{M}_i$, interpret the target with cues from the surrounding scene, or reason over multiple prompts $\{\mathbf{M}_i\}_{i=1}^{N}$.
For example, judging ordinal positions or distinguishing reflections from physical objects requires global scene context, while modeling interactions requires jointly understanding several prompted regions.

\noindent\textbf{Mask Prompt Encoding and RoI-Aligned Feature Replay.}
As illustrated in Fig.~\ref{fig:gar_v1_method}, GAR-v1 incorporates spatial guidance through a lightweight convolutional mask encoder.
The resulting mask embeddings are added to the vision transformer's patch embeddings via zero initialization, allowing the prompt branch to be seamlessly integrated into a pre-trained vision backbone.
The model encodes the full uncropped image to retain holistic scene context and high-resolution visual details.
For each prompted mask $\mathbf{M}_i$, its enclosing bounding box $b_i$ is derived, and RoI-Align~\cite{he2017mask} extracts the corresponding regional features directly from the full-image feature map $\mathbf{F}$:
\begin{equation}
    b_i = \operatorname{BBox}(\mathbf{M}_i),\qquad
    \mathbf{F}_i = \operatorname{RoIAlign}(\mathbf{F},b_i).
    \label{eq:gar_v1_replay}
\end{equation}
Both the global visual tokens and the replayed regional tokens $\mathbf{F}_i$ are projected into the language model for response generation.
Because $\mathbf{F}_i$ is extracted from the full-image feature map rather than an isolated crop, it preserves surrounding scene context and provides high-resolution local features to the language model.

\subsection{Multi-Stage Data Construction and GAR-Bench}
\label{sec:gar_v1_data}

\begin{figure}[!t]
    \centering
    \includegraphics[width=\figWide]{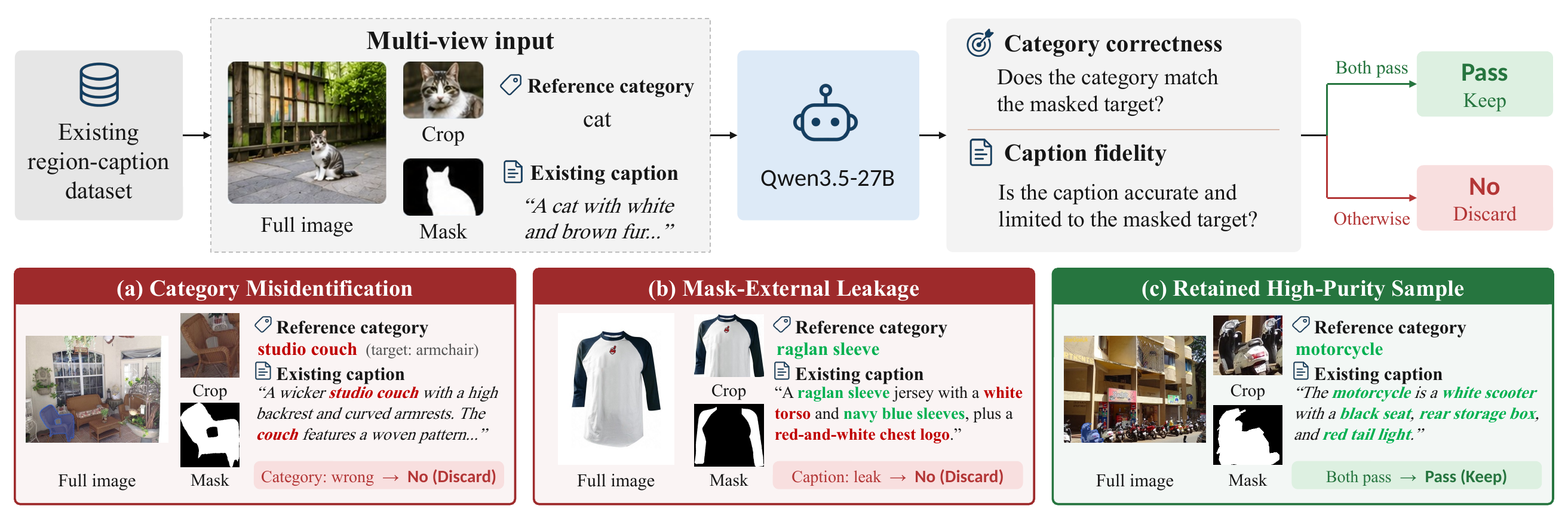}
    \caption{
    \textbf{Multi-View Caption Filtering workflow and representative examples.}
    Top: Qwen3.5-27B checks category correctness and caption fidelity using the full image, tight bounding-box crop, and crop-aligned binary mask $\mathbf{M}_i$.
    Bottom: Rejected noisy samples caused by (a) category misidentification and (b) mask-external leakage, alongside (c) a retained high-purity sample.
    }
    \label{fig:caption_filter}
\end{figure}

\noindent\textbf{Two-Round Data Construction.}
GAR-v1 builds its regional capabilities through a two-round data construction pipeline starting from Describe-Anything-1.5M (DAM)~\cite{lian2025describe}.
In the first round, an initial GAR-v1 model built on PerceptionLM-8B~\cite{cho2025perceptionlm} is trained on DAM as a seed captioner.
This seed captioner generates descriptions for Alpha-CLIP masks~\cite{sun2024alpha} from an ImageNet-21K~\cite{deng2009imagenet} subset, and Qwen2.5-72B~\cite{team2024qwen25} verifies them against ground-truth categories to construct Fine-Grained Dataset-456K.
In the second round, the same GAR-v1 model is retrained on both DAM and Fine-Grained Dataset-456K as a fine-grained captioner.
It describes individual objects in the Panoptic Scene Graph (PSG) dataset~\cite{yang2022panoptic}, and Qwen2.5-72B merges these descriptions with ground-truth scene-graph relations to synthesize 414K relation-aware samples.
These samples cover contextual object descriptions, relational QA pairs, and multiple-choice questions.
Finally, GAR-v1 adds mirror and non-entity reasoning data to form the complete training set.

\noindent\textbf{GAR-Bench Evaluation Suite.}
To evaluate region understanding beyond single-object captioning, GAR-v1 introduces \textbf{GAR-Bench} with two subsets.
\textit{GAR-Bench-Cap} includes 204 multi-prompt relational captioning cases under simple and detailed protocols.
\textit{GAR-Bench-VQA} consists of 424 multiple-choice questions on fine-grained attribute perception and compositional reasoning.

\subsection{Remaining Challenges}
\label{sec:gar_v1_challenges}

\noindent\textbf{Annotation Noise in Automated Regional Corpora.}
Large-scale regional caption datasets such as DAM and Fine-Grained Dataset-456K are synthesized by automated MLLM pipelines.
Our Multi-View Caption Filtering in Sec.~\ref{sec:gar_v2} rejects 40.8\% of DAM samples and 34.1\% of Fine-Grained Dataset-456K samples.
Common errors include wrong object categories, mask-external leakage, unsupported attributes, and unclear visual evidence.
Such noise limits the performance of specialized region experts on stronger foundation backbones.

\noindent\textbf{Architectural Intrusion and Catastrophic Forgetting.}
The dedicated mask encoder and RoI feature replay modify the original vision-language architecture and prevent direct deployment in standard inference engines.
Meanwhile, full-parameter SFT on regional data causes severe catastrophic forgetting under both mask and bounding-box inputs.
Across 11 general multimodal benchmarks, average accuracy drops by 8.6 to 26.6 points, especially on OCR, chart analysis, and mathematical reasoning.
These two challenges motivate \textbf{GAR-v2} and \textbf{GAR-Lite}.
We first curate cleaner regional supervision to scale a stronger region expert, and then transfer its skills into an original MLLM via privileged dual-teacher on-policy distillation.

\section{GAR-v2 and GAR-Lite}
\label{sec:gar_v2_main}

Building on the GAR formulation in Sec.~\ref{sec:gar}, this section presents two models: a region expert, \textbf{GAR-v2}, and a student distilled from it, \textbf{GAR-Lite}.
First, we build the 2B--9B \textbf{GAR-v2} expert family on native-resolution Qwen3.5 backbones~\cite{qwen2026qwen35} (Sec.~\ref{sec:gar_v2}).
It keeps GAR-v1's mask-conditioned encoding and RoI-Aligned Feature Replay architecture, but trains on a filtered and expanded regional corpus.
We then introduce an asymmetric student--teacher input design (Sec.~\ref{sec:asymmetric_input}) and a two-stage dual-teacher on-policy distillation framework (Sec.~\ref{sec:distill}) to transfer GAR-v2's mask-grounded expertise into an original Qwen3.5 model, \textbf{GAR-Lite}, while largely retaining general multimodal capabilities.
Finally, Sec.~\ref{sec:infra} describes our training and vLLM serving infrastructure.

\subsection{Multi-View Caption Filtering and Expert Scaling}
\label{sec:gar_v2}

\noindent\textbf{Multi-View Caption Filtering.}
As noted in Sec.~\ref{sec:gar_v1_challenges}, automated region captions suffer from two main failure modes.
First, small, thin, or occluded target masks are often mislabeled as nearby salient objects (Fig.~\ref{fig:caption_filter}a).
Second, captions frequently leak background scenes or neighboring entities outside the binary mask $\mathbf{M}_i$ (Fig.~\ref{fig:caption_filter}b).
Re-captioning from scratch risks style drift and discards fine-grained label priors.
Instead, we propose \textbf{Multi-View Caption Filtering} with Qwen3.5-27B~\cite{qwen2026qwen35} to purify existing captions (Fig.~\ref{fig:caption_filter}, top).
For each instance, Qwen3.5-27B receives the full image $\mathbf{I}$, a tight bounding-box crop $\operatorname{Crop}(\mathbf{I}, b_i)$, a crop-aligned binary mask $\mathbf{M}_i$, the reference category, and the original caption.
It inspects only the white-mask foreground without rewriting the text, and keeps a sample only when it passes both \textit{category correctness} and \textit{caption fidelity} (Fig.~\ref{fig:caption_filter}c).
This filter retains 861,955 of 1,456,787 samples in DAM (40.8\% rejected) and 279,534 of 424,508 samples in Fine-Grained Dataset-456K (34.1\% rejected).
Despite using 740K fewer captions, the filtered subset outperforms both the raw data and a size-matched random subset (Sec.~\ref{sec:ablation}, Appendix~\ref{app:audit_details}).

We further verify filtering quality through a blind human audit of 400 stratified DAM samples, with 200 retained and 200 rejected samples weighted back to the full dataset (Appendix~\ref{app:audit_details}).
The filter raises the strict clean rate from 53.6\% to 66.0\% ($+12.4\%$) with 64.5\% rejection precision and 56.6\% weighted recall.
It also lifts the major-defect-free rate from 71.3\% to 83.5\% ($+12.2\%$) at 65.9\% weighted major-defect recall.
Meanwhile, 35.5\% of rejected captions remain clean, confirming that the 40.8\% rejection rate reflects conservative filtering rather than raw noise prevalence.

\begin{table}[!t]
\centering
\small
\caption{
Training datasets for GAR-v1 and GAR-v2.
Compared with GAR-v1, GAR-v2 filters the caption data to improve quality and augments the region-reasoning mixture with VCR and Osprey.
}
\label{tab:data_mix}
\setlength{\tabcolsep}{8pt}
\renewcommand{\arraystretch}{1.1}
\fitwidth{
    \begin{tabular}{@{}llr@{}}
    \toprule[0.15em]
    \textbf{Group} & \textbf{Data / Change} & \textbf{Total \#} \\
    \midrule
    \multicolumn{3}{@{}l}{\textit{GAR-v1}} \\
    \addlinespace[2pt]
    \hspace{0.8em}Detailed Caption & DAM, Fine-Grained Dataset-456K & 1,881,295 \\
    \hspace{0.8em}Region Reasoning & Rel.\ Caption, Rel.\ QA, Rel.\ MCQ, Mirror QA, Mirror MCQ & 511,111 \\
    \addlinespace[3pt]
    \midrule
    \addlinespace[2pt]
    \multicolumn{3}{@{}l}{\textit{GAR-v2}\quad\textnormal{\scriptsize(changes from GAR-v1)}} \\
    \addlinespace[2pt]
    \hspace{0.8em}Detailed Caption & Filtered GAR-v1 caption mixture & 1,141,489 \\
    \hspace{0.8em}Region Reasoning & GAR-v1 + VCR, Osprey & 860,811 \\
    \bottomrule[0.15em]
    \end{tabular}}
\end{table}

\noindent\textbf{Reasoning Expansion and Expert Scaling.}
Tab.~\ref{tab:data_mix} summarizes the complete training mixtures of GAR-v1 (2.39M samples) and GAR-v2 (2.00M samples) across Detailed Caption and Region Reasoning.
In GAR-v2, the Detailed Caption group (1,141,489 samples) replaces the raw DAM and Fine-Grained Dataset-456K captions with our filtered subsets.
The Region Reasoning group (860,811 samples) retains the 511,111 relational and mirror reasoning samples from GAR-v1, and adds 234,377 commonsense MCQ samples from VCR~\cite{zellers2019vcr} along with 115,323 multi-granularity regional QA pairs from Osprey~\cite{yuan2024osprey} covering short-form, part-level, conversational, and LVIS queries.
We train our specialized \textbf{GAR-v2} expert family on this 2.00M mixture across the native dynamic-resolution Qwen3.5 series at 2B, 4B, and 9B scales~\cite{qwen2026qwen35}.
GAR-v2 shares the exact same mask prompt encoder and $16\times 16$ RoI-Aligned Feature Replay architecture as GAR-v1 (Sec.~\ref{sec:revisit_gar}, Fig.~\ref{fig:gar_v1_method}), applying RoI-Align on the spatially merged visual feature map of Qwen3.5.

\subsection{Asymmetric Student--Teacher Inputs}
\label{sec:asymmetric_input}

\begin{figure}[!t]
    \centering
    \includegraphics[width=\figWide]{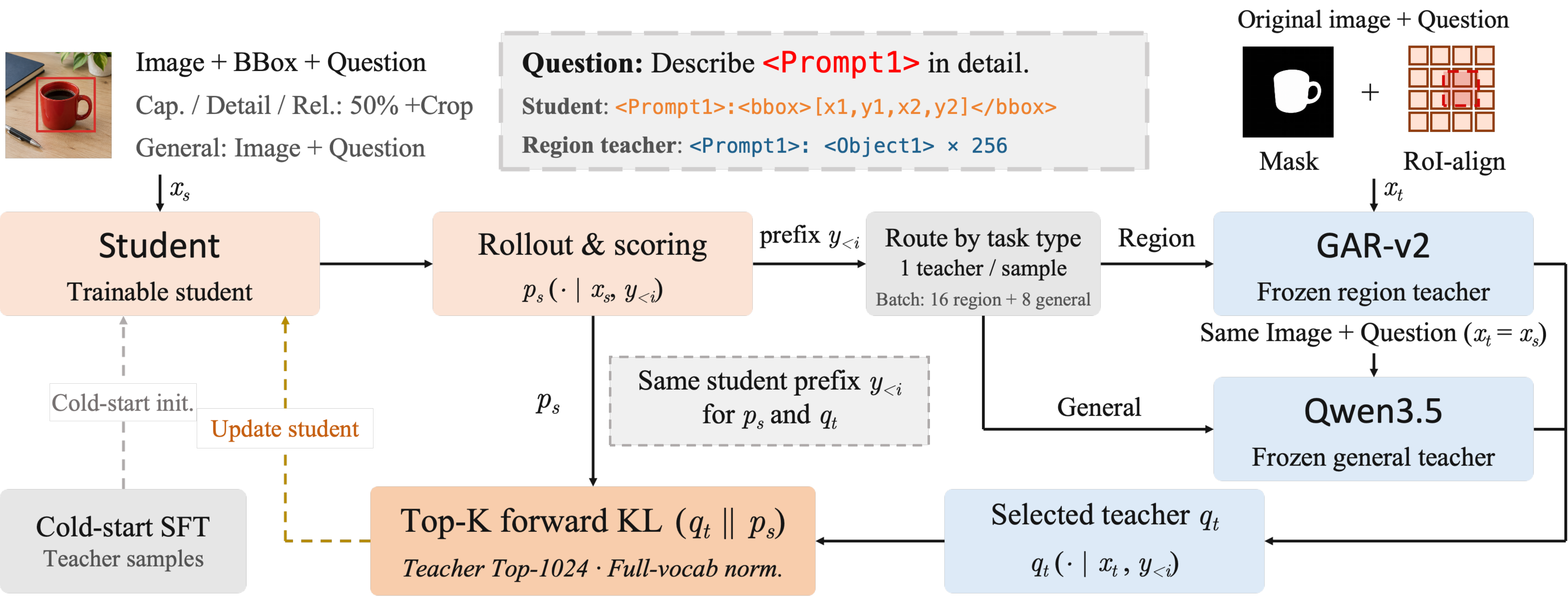}
    \caption{
    \textbf{Overview of Two-Stage Dual-Teacher On-Policy Distillation (OPD).}
    The original student model (\textbf{GAR-Lite}) generates responses on-policy using native visual inputs, while the frozen region expert (\textbf{GAR-v2}, conditioned on masks and RoI features) and the frozen base model (\textbf{Qwen3.5}) provide token-level Top-$K$ KL supervision on regional and general streams, respectively.
    }
    \label{fig:region_opd}
\end{figure}

\noindent\textbf{Input Bottleneck Diagnosis.}
To deploy regional comprehension in standard MLLM pipelines without custom mask encoders, RoI replay modules, or catastrophic forgetting, we transfer GAR-v2's capabilities into an \textit{original} Qwen3.5 student model, termed \textbf{GAR-Lite} (Fig.~\ref{fig:region_opd}).
Our diagnostic study on zero-shot Qwen3.5 (Sec.~\ref{sec:ablation}, Tab.~\ref{tab:ablation_input_diag}) shows that pure bounding-box prompting on DLC-Bench is bottlenecked by local object recognition and foreground disambiguation rather than language generation.
Once ground-truth object categories are provided in the prompt, bounding-box and crop representations achieve comparable captioning scores.
Without ground-truth categories, however, pure bounding-box inputs lack high-resolution zoom-in for small objects, whereas isolated crops lose the global scene layout required for relational reasoning.

\noindent\textbf{Student Regional Input Protocol.}
Because GAR-Lite introduces no architectural changes, it represents regions exclusively through the native multimodal interface of Qwen3.5, binding each region reference \texttt{<PromptK>} to its normalized bounding-box coordinates \texttt{<bbox>$[x_1, y_1, x_2, y_2]$</bbox>} in the prompt (Fig.~\ref{fig:region_opd}, top).
During on-policy training, for single-region \emph{detailed} captioning prompts we randomly sample between two native student views with equal probability:
\begin{equation}
    \mathbf{x}_{\mathrm{S}}^{\mathrm{reg}} =
    \left\{
    \begin{aligned}
        &(\mathbf{I}, b_1, T), &&\;\text{w.p. } 1/2, \\
        &(\mathbf{I}, b_1, \operatorname{Crop}(\mathbf{I}, b_1), T), &&\;\text{w.p. } 1/2.
    \end{aligned}
    \right.
    \label{eq:student_input}
\end{equation}
The bbox-only view $(\mathbf{I}, b_1, T)$ keeps the student familiar with standard box-prompted layouts, while the bbox$+$crop view supplies high-resolution local visual tokens via Qwen3.5's native multi-image interface to compensate for the absence of RoI feature replay.
For all other regional prompts during training, including multi-region relation captioning, relational QA, and multiple-choice questions, the student receives the full image and bounding-box coordinates $\mathbf{x}_{\mathrm{S}}^{\mathrm{reg}} = (\mathbf{I}, \{b_i\}_{i=1}^{N}, T)$ without crops, preserving global spatial layout and avoiding coordinate-to-image binding ambiguity.
At inference time, single-region detailed captioning always uses the bbox$+$crop view, whereas relational and reasoning prompts remain bbox-only.

\noindent\textbf{Privileged Teacher and Shared General Inputs.}
For the same regional query, rather than training a separate box-prompted teacher, we directly reuse the frozen size-matched mask expert \textbf{GAR-v2} ($\pi_{\mathrm{R}}$) across the 2B, 4B, and 9B scales as a privileged teacher (Fig.~\ref{fig:region_opd}, top-right).
This teacher receives $\mathbf{x}_{\mathrm{T}}^{\mathrm{reg}} = (\mathbf{I}, \mathcal{M}, T)$ with binary masks and $16\times 16$ RoI-replayed visual tokens bound to each \texttt{<PromptK>}.
On general multimodal instruction prompts spanning OCR, chart/document QA, and mathematical reasoning, both the student and the frozen general teacher \textbf{Qwen3.5} ($\pi_{\mathrm{G}}$) receive the identical standard input $\mathbf{x}^{\mathrm{gen}} = (\mathbf{I}, T)$.

\subsection{Two-Stage Dual-Teacher On-Policy Distillation}
\label{sec:distill}

\noindent\textbf{Distillation Prompt Streams.}
Our distillation framework requires only input prompts during on-policy optimization and combines two paired prompt streams totaling 90K prompts.
The regional stream $\mathcal{D}_{\mathrm{reg}}$ contains 60K prompts sampled across single-region detailed captioning (DAM and Fine-Grained Dataset-456K), multi-region relational QA, multiple-choice questions, and mirror/non-entity QA.
The general stream $\mathcal{D}_{\mathrm{gen}}$ contains 30K general multimodal instruction prompts spanning general VQA, OCR, document/chart comprehension, and visual reasoning.

\noindent\textbf{Stage 1: Lightweight Teacher Cold-Start.}
Although on-policy distillation already works directly from the base model (Tab.~\ref{tab:ablation_opd_paradigm}), initializing from a base model unfamiliar with \texttt{<PromptK>} references and structured multi-region outputs is slightly less effective on regional tasks.
We therefore precede on-policy training with a lightweight teacher cold-start stage derived from the same 90K prompt pool (Fig.~\ref{fig:region_opd}, bottom-left).
Using greedy decoding, we query $\pi_{\mathrm{R}}$ with $\mathbf{x}_{\mathrm{T}}^{\mathrm{reg}}$ on the 60K regional prompts $\mathcal{D}_{\mathrm{reg}}$, and query $\pi_{\mathrm{G}}$ on the 30K general prompts $\mathcal{D}_{\mathrm{gen}}$ to collect offline responses.
After discarding 919 length-truncated general responses without duplicating remaining prompts, we fine-tune the student for one epoch on the resulting 89,081 samples (60K regional and 29,081 general) under its asymmetric inputs $\mathbf{x}_{\mathrm{S}}^{\mathrm{reg}}$ and $\mathbf{x}^{\mathrm{gen}}$, with full per-scale training schedules detailed in Appendix~\ref{app:train_hparams}.
Stage~2 on-policy distillation then restores those 919 general prompts to form the full 90K prompt pool since no offline targets are required.
Because this cold-start stage uses only a compact prompt pool with one-third self-generated general responses from $\pi_{\mathrm{G}}$, it gently aligns the student's regional output format and yields extra regional gains in Stage~2 without causing the general-capability collapse of 2.00M full-data regional SFT.

\noindent\textbf{Stage 2: Dual-Teacher On-Policy Distillation.}
Starting from the cold-start checkpoint, we perform dual-teacher on-policy distillation (OPD; Fig.~\ref{fig:region_opd}).
Given a regional prompt $\mathbf{x}_{\mathrm{S}}^{\mathrm{reg}} \sim \mathcal{D}_{\mathrm{reg}}$, the student policy $\pi_{\theta}$ samples an on-policy trajectory $y = (y_1, \dots, y_{|y|}) \sim \pi_{\theta}(\cdot \,|\, \mathbf{x}_{\mathrm{S}}^{\mathrm{reg}})$.
At each response token position $t$, the frozen region teacher $\pi_{\mathrm{R}}$ evaluates the exact same student-generated prefix $y_{<t}$ conditioned on its privileged mask and RoI input $\mathbf{x}_{\mathrm{T}}^{\mathrm{reg}}$.
Let $\mathcal{V}_t^{(K)}$ denote the top-$K$ vocabulary subset under $\pi_{\mathrm{R}}(\cdot \,|\, \mathbf{x}_{\mathrm{T}}^{\mathrm{reg}}, y_{<t})$ with $K=1024$.
The regional distillation objective minimizes the sequence-averaged token-level forward KL divergence:
\begin{equation}
    \begin{aligned}
        &\mathcal{L}_{\mathrm{reg}}(\theta) =
        \mathbb{E}_{\substack{\mathbf{x}_{\mathrm{S}}^{\mathrm{reg}} \sim \mathcal{D}_{\mathrm{reg}} \\ y \sim \pi_{\theta}(\cdot \,|\, \mathbf{x}_{\mathrm{S}}^{\mathrm{reg}})}}
        \!\Bigg[
            \frac{1}{|y|} \sum_{t=1}^{|y|} \\[-3pt]
        &\;\;
            \operatorname{KL}_{\mathcal{V}_t^{(K)}} \!\Big(
                \pi_{\mathrm{R}}(\cdot \,|\, \mathbf{x}_{\mathrm{T}}^{\mathrm{reg}}, y_{<t})
                \,\Big\|\,
                \pi_{\theta}(\cdot \,|\, \mathbf{x}_{\mathrm{S}}^{\mathrm{reg}}, y_{<t})
            \Big)
        \Bigg],
    \end{aligned}
    \label{eq:opd_reg}
\end{equation}
where $\operatorname{KL}_{\mathcal{V}_t^{(K)}}(q_t \| p_t) = \sum_{v \in \mathcal{V}_t^{(K)}} q_t(v)\big(\log q_t(v) - \log p_t(v)\big)$ is the truncated forward KL summed over the teacher's top-$K$ tokens using full-vocabulary softmax probabilities, with stop-gradient applied to the sampled trajectory $y$.
When bounding-box ambiguity causes the student to hallucinate background objects or wrong attributes, $\pi_{\mathrm{R}}$ leverages the exact binary mask $\mathbf{M}_i$ to assign low probability to those tokens on the shared prefix $y_{<t}$.
This provides targeted token-level correction without forcing the student to memorize unreachable offline trajectories.

\noindent\textbf{General Capability Preservation and Batch Routing.}
To prevent distribution drift on general multimodal tasks during regional optimization, the frozen base teacher $\pi_{\mathrm{G}}$ regularizes the student on general prompts $\mathbf{x}^{\mathrm{gen}} \sim \mathcal{D}_{\mathrm{gen}}$.
With stop-gradient on the rollout $y \sim \pi_{\theta}(\cdot \,|\, \mathbf{x}^{\mathrm{gen}})$ and $\mathcal{V}_t^{(K)}$ taken as the top-$K$ subset under $\pi_{\mathrm{G}}(\cdot \,|\, \mathbf{x}^{\mathrm{gen}}, y_{<t})$, the general loss is:
\begin{equation}
    \begin{aligned}
        &\mathcal{L}_{\mathrm{gen}}(\theta) =
        \mathbb{E}_{\substack{\mathbf{x}^{\mathrm{gen}} \sim \mathcal{D}_{\mathrm{gen}} \\ y \sim \pi_{\theta}(\cdot \,|\, \mathbf{x}^{\mathrm{gen}})}}
        \!\Bigg[
            \frac{1}{|y|} \sum_{t=1}^{|y|} \\[-3pt]
        &\;\;
            \operatorname{KL}_{\mathcal{V}_t^{(K)}} \!\Big(
                \pi_{\mathrm{G}}(\cdot \,|\, \mathbf{x}^{\mathrm{gen}}, y_{<t})
                \,\Big\|\,
                \pi_{\theta}(\cdot \,|\, \mathbf{x}^{\mathrm{gen}}, y_{<t})
            \Big)
        \Bigg].
    \end{aligned}
    \label{eq:opd_gen}
\end{equation}
In each training step, we construct a deterministic mixed batch of $B=24$ prompts, routing $B_{\mathrm{reg}}=16$ regional prompts (8 detailed captioning and 8 relational/QA) to $\pi_{\mathrm{R}}$ and $B_{\mathrm{gen}}=8$ general prompts to $\pi_{\mathrm{G}}$.
Averaging the sequence-mean token-level KL across all 24 trajectories gives:
\begin{equation}
    \mathcal{L}_{\mathrm{OPD}}(\theta) = \frac{B_{\mathrm{reg}}}{B}\,\mathcal{L}_{\mathrm{reg}}(\theta) + \frac{B_{\mathrm{gen}}}{B}\,\mathcal{L}_{\mathrm{gen}}(\theta),
    \label{eq:mopd_total}
\end{equation}
where $B_{\mathrm{reg}}/B = 2/3$ and $B_{\mathrm{gen}}/B = 1/3$ match the 60K$:$30K dataset ratio over one epoch of 3,750 steps (see Sec.~\ref{sec:ablation} for ablations on distillation design choices).

\subsection{Training and Inference Infrastructure}
\label{sec:infra}

\begin{table}[!t]
    \centering\small
    \caption{
    Offline inference efficiency on 1,000 DAM regional captioning requests on a single NVIDIA H100 GPU (greedy decoding, max 256 new tokens, mean over 3 runs; CPU preprocessing excluded).
    }
    \label{tab:vllm_main}
    \setlength{\tabcolsep}{4.5pt}
    \fitwidth{
    \begin{tabular}{l l c c c c c}
    \toprule[0.15em]
    \textbf{Model} & \textbf{Backend} & \textbf{Plugin} & \textbf{Exec.\ Time (s)} $\downarrow$ & \textbf{Req./s} $\uparrow$ & \textbf{Tok./s} $\uparrow$ & \textbf{Speedup} \\
    \midrule
    GAR-v2-2B & HF ($\text{BS}=1$) & Required & $1451.9{\scriptstyle\,\pm\,1.7}$ & $0.69$ & $36.9$ & -- \\
    GAR-v2-2B & HF ($\text{BS}=16$) & Required & $310.3{\scriptstyle\,\pm\,0.6}$ & $3.22$ & $173.3$ & $1.0\times$ \\
    GAR-v2-2B & vLLM Plugin & Required & $\mathbf{56.2}{\scriptstyle\,\pm\,0.4}$ & $\mathbf{17.81}$ & $942.7$ & $\mathbf{5.5\times}$ \\
    GAR-Lite-2B & Native vLLM & None & $57.5{\scriptstyle\,\pm\,1.8}$ & $17.40$ & $\mathbf{966.5}$ & $5.4\times$ \\
    \midrule
    GAR-v2-4B & HF ($\text{BS}=16$) & Required & $419.4{\scriptstyle\,\pm\,0.5}$ & $2.39$ & $126.0$ & $1.0\times$ \\
    GAR-v2-4B & vLLM Plugin & Required & $\mathbf{75.3}{\scriptstyle\,\pm\,0.1}$ & $\mathbf{13.28}$ & $\mathbf{699.3}$ & $\mathbf{5.6\times}$ \\
    GAR-Lite-4B & Native vLLM & None & $79.9{\scriptstyle\,\pm\,2.0}$ & $12.53$ & $668.2$ & $5.2\times$ \\
    \midrule
    GAR-v2-9B & HF ($\text{BS}=16$) & Required & $503.0{\scriptstyle\,\pm\,0.7}$ & $1.99$ & $105.7$ & $1.0\times$ \\
    GAR-v2-9B & vLLM Plugin & Required & $\mathbf{114.5}{\scriptstyle\,\pm\,0.2}$ & $\mathbf{8.74}$ & $\mathbf{462.3}$ & $\mathbf{4.4\times}$ \\
    GAR-Lite-9B & Native vLLM & None & $120.7{\scriptstyle\,\pm\,2.0}$ & $8.29$ & $442.2$ & $4.2\times$ \\
    \bottomrule[0.15em]
    \end{tabular}}
\end{table}

\noindent
\textbf{Training.}
We build our training stack upon \texttt{ms-swift}~\cite{zhao2025swift} and \texttt{verl}~\cite{sheng2024verl}.
We conduct SFT for GAR-v2 and the cold-start student in \texttt{ms-swift}.
A modular plugin injects the convolutional mask embedding and post-merger $16\times 16$ RoI-Align feature replay into Qwen3.5 without intrusive changes.
For dual-teacher OPD, we extend \texttt{verl} with an FSDP2 actor for student rollout and policy updates, paired with a distributed Transformers teacher worker.
In a single forward pass, this worker routes each trajectory to $\pi_{\mathrm{R}}$ or $\pi_{\mathrm{G}}$ and returns token-level Top-$K$ log-probabilities.

\noindent
\textbf{Inference.}
We support \textbf{GAR-v2} in vLLM~\cite{kwon2023vllm} via a lightweight plugin that schedules full-image visual tokens and replayed $16\times 16$ RoI tokens under continuous batching.
In contrast, \textbf{GAR-Lite} keeps the original Qwen3.5 architecture and runs directly on standard vLLM without custom plugins or binary masks.
To compare inference efficiency, we benchmark 1,000 DAM single-region captioning requests on a single NVIDIA H100 GPU in \texttt{bf16} with greedy decoding and up to 256 new tokens, averaging model execution time over three runs with CPU preprocessing excluded (see Appendix~\ref{app:infer_efficiency} for the full breakdown).
As shown in Tab.~\ref{tab:vllm_main}, vLLM brings large speedups over Hugging Face Transformers (HF) across all three scales.
At 2B, GAR-v2 requires 1451.9\,s under sequential HF ($\text{BS}=1$) and 310.3\,s under batched HF ($\text{BS}=16$), whereas our vLLM plugin finishes in 56.2\,s at 942.7\,tok./s, achieving $25.8\times$ and $5.5\times$ speedups, respectively.
Relative to batched HF at $\text{BS}=16$, the vLLM plugin also cuts runtime from 419.4\,s to 75.3\,s at 4B ($5.6\times$) and from 503.0\,s to 114.5\,s at 9B ($4.4\times$).
Running natively on standard vLLM with bbox$+$crop inputs, GAR-Lite matches this throughput closely across all scales, reaching 57.5\,s ($5.4\times$) at 2B, 79.9\,s ($5.2\times$) at 4B, and 120.7\,s ($4.2\times$) at 9B relative to batched HF ($\text{BS}=16$).

\section{Experiments}
\label{sec:exp}

\subsection{Experimental Setup}
\label{sec:setup}

\noindent\textbf{Implementation Details.}
All GAR-v2 and GAR-Lite models are initialized from the Qwen3.5 family~\cite{qwen2026qwen35} at 2B, 4B, and 9B scales.
We train GAR-v2 with full-parameter SFT for one epoch using AdamW, a peak learning rate of $2\times 10^{-5}$, cosine decay with 3\% warm-up, a maximum sequence length of 16,384, \texttt{bf16} precision, and DeepSpeed ZeRO-2.
Each image is capped at 4,352 visual tokens under native dynamic resolution, and RoI-Align extracts $16\times 16$ regional tokens per prompted region.
For GAR-Lite, each student pairs with a size-matched frozen GAR-v2 regional teacher and a Qwen3.5 general teacher.
Training starts with one epoch of offline cold-start SFT at a learning rate of $1\times 10^{-5}$.
It then runs one epoch of dual-teacher OPD on the 90K-prompt pool at a learning rate of $3\times 10^{-7}$, using sampling temperature 1.0 and Top-$K$ forward KL at $K=1024$.
During distillation, single-region detailed captioning prompts are split evenly between bbox-only and bbox$+$crop views, while all other regional prompts use bbox-only.
Full training hyperparameters are summarized in Appendix~\ref{app:train_hparams}.

\begin{table}[!t]
    \centering\footnotesize
    \caption{
    Comparison on GAR-Bench-VQA (\%).
    $*$ marks a multi-prompt subtask, and $^\dag$ denotes thinking mode.
    Bold and underlined numbers denote the best and second-best results, respectively.
    }
    \label{tab:garbench}
    \setlength{\tabcolsep}{4.5pt}
    \fullwidthtab{
    \begin{tabular}{l c cccc ccc}
    \toprule[0.15em]
    \multirow{2}{*}{\textbf{Method}} & \multirow{2}{*}{\textbf{Overall}} & \multicolumn{4}{c}{\textbf{Perception (198)}} & \multicolumn{3}{c}{\textbf{Reasoning (226)}} \\
    \cmidrule(lr){3-6}
    \cmidrule(lr){7-9}
    & & \makecell{\textbf{Color}\\\textbf{(69)}} & \makecell{\textbf{Shape}\\\textbf{(64)}} & \makecell{\textbf{Texture}\\\textbf{(29)}} & \makecell{\textbf{Material}\\\textbf{(36)}} & \makecell{\textbf{Position}\\\textbf{(64)}} & \makecell{\textbf{Non-Entity}$^*$\\ \textbf{(61)}} & \makecell{\textbf{Relation}$^*$\\ \textbf{(101)}} \\
    \midrule
    GPT-4o~\cite{gpt4o} & 55.3 & 34.8 & 65.3 & 48.3 & 52.8 & 57.8 & 60.2 & 61.4 \\
    o3$^\dag$~\cite{o3} & 61.6 & 58.0 & \textbf{70.3} & 55.2 & 63.9 & 54.7 & 49.2 & 71.3 \\
    Gemini-2.5-Pro$^\dag$~\cite{gemini-2.5-pro} & 66.0 & 62.3 & \underline{68.8} & 58.6 & 66.7 & 64.1 & 64.9 & 70.3 \\
    \midrule
    Qwen3.5-2B~\cite{qwen2026qwen35}     & 46.0 & 69.6 & 62.5 & 65.5 & \underline{72.2} & 21.9 & 24.6 & 32.7 \\
    Qwen3.5-4B~\cite{qwen2026qwen35}     & 53.8 & \textbf{76.8} & 60.9 & 62.1 & \textbf{75.0} & 50.0 & 29.5 & 40.6 \\
    Qwen3.5-9B~\cite{qwen2026qwen35}     & 52.6 & 66.7 & \textbf{70.3} & \underline{79.3} & \textbf{75.0} & 25.0 & 32.8 & 45.5 \\
    Qwen3.5-27B~\cite{qwen2026qwen35}    & 58.5 & 68.1 & \textbf{70.3} & 75.9 & \underline{72.2} & 37.5 & 27.9 & 66.3 \\
    \midrule
    Sa2VA-8B~\cite{yuan2025sa2va}       & 34.3 & 39.1 & 45.3 & 29.6 & 30.6 & 54.7 & 21.3 & 21.8 \\
    VP-SPHINX-13B~\cite{lin2025draw}  & 37.5 & 33.3 & 25.0 & 44.8 & 38.9 & 60.9 & 34.3 & 32.7 \\
    DAM-3B~\cite{lian2025describe}         & 38.2 & 55.1 & 39.1 & 41.4 & 36.1 & 31.3 & 36.1 & 31.7 \\
    PAM-3B~\cite{lin2025perceive}         & 2.4  & 2.9  & 3.1  & 6.9  & 5.6  & 1.6  & 1.6  & 0.0  \\
    PixelRefer-2B~\cite{yuan2025pixelrefer}  & 56.4 & 59.4 & 51.6 & 62.1 & 58.3 & \textbf{75.0} & 32.8 & 57.4 \\
    PixelRefer-7B~\cite{yuan2025pixelrefer}  & 62.7 & 69.6 & 56.2 & 72.4 & 63.9 & 67.2 & 41.0 & 69.3 \\
    GAR-v1-1B~\cite{wang2026gar}      & 50.6 & 55.1 & 46.9 & 69.0 & 47.2 & 21.9 & 62.3 & 56.4 \\
    GAR-v1-8B~\cite{wang2026gar}      & 59.9 & 59.4 & 54.7 & 75.9 & 52.8 & 48.4 & 60.7 & 68.3 \\
    \midrule
    GAR-v2-2B      & \underline{74.5} & \underline{75.4} & \underline{68.8} & 69.0 & 61.1 & 68.8 & \textbf{78.7} & 85.1 \\
    GAR-v2-4B      & 71.9 & 73.9 & 56.2 & \textbf{82.8} & 63.9 & 56.2 & 73.8 & \underline{89.1} \\
    GAR-v2-9B      & \textbf{75.0} & \textbf{76.8} & 60.9 & \textbf{82.8} & 61.1 & 59.4 & \underline{77.1} & \textbf{94.1} \\
    GAR-Lite-2B    & 67.7 & 63.8 & 67.2 & 48.3 & 61.1 & \underline{73.4} & 67.2 & 75.2 \\
    GAR-Lite-4B    & 73.1 & 69.6 & 62.5 & \underline{79.3} & 61.1 & 68.8 & 73.8 & 87.1 \\
    GAR-Lite-9B    & 74.3 & 72.5 & 67.2 & 72.4 & 58.3 & \textbf{75.0} & 70.5 & 88.1 \\
    \bottomrule[0.15em]
    \end{tabular}}
\end{table}

\noindent\textbf{Benchmarks.}
We evaluate both region-level understanding and general multimodal capabilities.
For region-level evaluation, we use six benchmarks.
GAR-Bench~\cite{wang2026gar} includes \textit{GAR-Bench-VQA} with 424 multiple-choice perception and reasoning questions, and \textit{GAR-Bench-Cap} with 204 localized relational captioning cases.
DLC-Bench~\cite{lian2025describe} and ParaDLC~\cite{sun2026perceptiondlm} assess single-region and parallel multi-region detailed captioning, respectively.
Ferret-Bench~\cite{you2023ferret} and MDVP-Bench~\cite{lin2025draw} evaluate zero-shot referring description and box captioning.
For general multimodal evaluation, we test 11 benchmarks using VLMEvalKit~\cite{duan2024vlmevalkit} with its default prompt: MMBench-DEV-EN-v1.1~\cite{liu2023mmbench}, MMStar~\cite{chen2024mmstar}, MMMU-VAL~\cite{yue2024mmmu}, OCRBench~\cite{liu2023ocrbench}, AI2D~\cite{kembhavi2016ai2d}, ChartQA~\cite{masry2022chartqa}, DocVQA~\cite{mathew2021docvqa}, HallusionBench~\cite{guan2024hallusionbench}, POPE~\cite{li2023pope}, MathVista-MINI~\cite{lu2023mathvista}, and RealWorldQA~\cite{xai2024realworldqa}.

\noindent\textbf{Evaluation Protocols.}
For LLM-based scoring, we use the standard text-only LLaMA-3 judge~\cite{grattafiori2024llama3} on DLC-Bench and ParaDLC.
We use GPT-5-mini~\cite{gpt5mini} as a unified judge for GAR-Bench-Cap, Ferret-Bench, and MDVP-Bench, since GPT-4V is deprecated.
Earlier GPT-4o results from our conference version~\cite{wang2026gar} are archived in Appendix~\ref{app:conf_ferret}.
All Qwen3.5 baselines, GAR-v2, and GAR-Lite run in \emph{non-thinking mode}, whereas o3 and Gemini-2.5-Pro in Tab.~\ref{tab:garbench} use thinking mode, marked with $^\dag$.
For region inputs, mask-based models including GAR-v1-1B, GAR-v1-8B, GAR-v2, DAM, PixelRefer, Sa2VA, and PAM take binary masks.
On Ferret-Bench and MDVP-Bench, these models use SAM~\cite{kirillov2023segment} to convert bounding boxes into masks.
GAR-Lite and Qwen3.5 baselines use bbox-only inputs on GAR-Bench-VQA and GAR-Bench-Cap, and bbox$+$crop inputs on DLC-Bench, ParaDLC, Ferret-Bench, and MDVP-Bench.
In Tab.~\ref{tab:garbench}, the private models GPT-4o, o3, and Gemini-2.5-Pro follow the separated global-image and local-mask protocol from~\cite{wang2026gar}.
These private rows and the legacy baselines Sa2VA-8B, VP-SPHINX-13B, and PAM-3B are cited from~\cite{wang2026gar}, while all other rows in Tabs.~\ref{tab:garbench}--\ref{tab:ferret} are evaluated under our unified protocols.

\subsection{Main Results}
\label{sec:main_results}

\begin{table}[!t]
\centering\footnotesize
\begin{minipage}[b]{0.425\textwidth}
    \centering
    \caption{
    Comparison of localized relational captioning on GAR-Bench-Cap (\%).
    All models are evaluated with GPT-5-mini~\cite{gpt5mini}.
    Bold and underlined numbers denote the best and second-best results, respectively.
    }
    \label{tab:ourcap}
    \setlength{\tabcolsep}{3.0pt}
    \fitwidth{
    \begin{tabular}{l ccc}
    \toprule[0.15em]
    \textbf{Method} & \makecell{\textbf{Overall}\\\textbf{(204)}} & \makecell{\textbf{Simple}\\\textbf{(97)}} & \makecell{\textbf{Detailed}\\\textbf{(107)}} \\
    \midrule
    Qwen3.5-2B~\cite{qwen2026qwen35} & 47.5 & 37.1 & 57.0 \\
    Qwen3.5-4B~\cite{qwen2026qwen35} & 52.5 & 46.4 & 57.9 \\
    Qwen3.5-9B~\cite{qwen2026qwen35} & 55.9 & 49.5 & 61.7 \\
    Qwen3.5-27B~\cite{qwen2026qwen35} & 60.3 & 58.8 & 61.7 \\
    \midrule
    DAM-3B~\cite{lian2025describe} & 29.4 & 30.9 & 28.0 \\
    PixelRefer-2B~\cite{yuan2025pixelrefer} & 52.9 & 47.4 & 57.9 \\
    PixelRefer-7B~\cite{yuan2025pixelrefer} & 67.2 & 67.0 & 67.3 \\
    GAR-v1-1B~\cite{wang2026gar} & 61.3 & 55.7 & 66.4 \\
    GAR-v1-8B~\cite{wang2026gar} & 66.7 & 63.9 & \underline{69.2} \\
    \midrule
    GAR-v2-2B & \underline{74.0} & 77.3 & \textbf{71.0} \\
    GAR-v2-4B & \textbf{75.0} & \textbf{83.5} & 67.3 \\
    GAR-v2-9B & \textbf{75.0} & \underline{79.4} & \textbf{71.0} \\
    GAR-Lite-2B & 70.6 & 75.3 & 66.4 \\
    GAR-Lite-4B & 70.1 & 71.1 & \underline{69.2} \\
    GAR-Lite-9B & 70.1 & 71.1 & \underline{69.2} \\
    \bottomrule[0.15em]
    \end{tabular}}
\end{minipage}%
\hfill
\begin{minipage}[b]{0.545\textwidth}
    \centering
    \caption{
    Comparison of single-region and parallel multi-region detailed captioning on DLC-Bench~\cite{lian2025describe} and ParaDLC~\cite{sun2026perceptiondlm} (\%).
    We evaluate all models with the LLaMA-3 judge~\cite{grattafiori2024llama3}.
    Bold and underlined numbers denote the best and second-best results, respectively.
    }
    \label{tab:dlc}
    \setlength{\tabcolsep}{3.0pt}
    \fitwidth{
    \begin{tabular}{l ccc ccc}
    \toprule[0.15em]
    \multirow{2}{*}{\textbf{Method}} & \multicolumn{3}{c}{\textbf{DLC-Bench}} & \multicolumn{3}{c}{\textbf{ParaDLC}} \\
    \cmidrule(lr){2-4}
    \cmidrule(lr){5-7}
    & \textbf{Avg.} & \textbf{Pos.} & \textbf{Neg.} & \textbf{Avg.} & \textbf{Pos.} & \textbf{Neg.} \\
    \midrule
    Qwen3.5-2B~\cite{qwen2026qwen35}     & 48.3 & 30.4 & 66.2 & 46.7 & 21.8 & 71.5 \\
    Qwen3.5-4B~\cite{qwen2026qwen35}     & 47.5 & 28.2 & 66.8 & 44.6 & 19.8 & 69.4 \\
    Qwen3.5-9B~\cite{qwen2026qwen35}     & 56.0 & 40.5 & 71.4 & 45.0 & 21.0 & 69.1 \\
    Qwen3.5-27B~\cite{qwen2026qwen35}    & 51.6 & 34.8 & 68.4 & 46.1 & 23.7 & 68.5 \\
    \midrule
    DAM-3B~\cite{lian2025describe}         & 64.5 & 47.2 & 81.8 & 57.2 & 27.5 & 86.9 \\
    PixelRefer-2B~\cite{yuan2025pixelrefer}  & 66.1 & 46.8 & 85.4 & \underline{59.1} & 28.9 & \underline{89.4} \\
    PixelRefer-7B~\cite{yuan2025pixelrefer}  & \underline{68.3} & \underline{49.6} & \underline{87.0} & 55.8 & 26.5 & 85.1 \\
    GAR-v1-1B~\cite{wang2026gar}      & 67.9 & 48.9 & \underline{87.0} & 58.4 & 29.0 & 87.8 \\
    GAR-v1-8B~\cite{wang2026gar}      & 67.4 & \textbf{50.2} & 84.6 & \textbf{59.2} & 28.8 & \textbf{89.5} \\
    \midrule
    GAR-v2-2B      & 68.0 & 49.1 & \underline{87.0} & 57.8 & 28.6 & 86.9 \\
    GAR-v2-4B      & \underline{68.3} & \underline{49.6} & \underline{87.0} & 57.6 & 26.6 & 88.7 \\
    GAR-v2-9B      & 67.9 & 49.0 & 86.8 & 58.2 & 28.6 & 87.9 \\
    GAR-Lite-2B    & 61.7 & 40.1 & 83.2 & 58.5 & \textbf{32.2} & 84.9 \\
    GAR-Lite-4B    & 65.5 & 45.0 & 86.0 & 58.0 & 28.3 & 87.8 \\
    GAR-Lite-9B    & \textbf{68.4} & 48.7 & \textbf{88.0} & 58.5 & \underline{29.6} & 87.5 \\
    \bottomrule[0.15em]
    \end{tabular}}
\end{minipage}
\end{table}

\begin{table}[!t]
    \centering\footnotesize
    \caption{
    Comparison of general multimodal capability across 11 benchmarks under the default prompt (\%).
    Parentheses denote the change relative to the corresponding Qwen3.5 base model.
    Bold and underlined numbers denote the best and second-best results within each model scale, respectively.
    }
    \label{tab:general}
    \setlength{\tabcolsep}{2.5pt}
    \fullwidthtab{
    \begin{tabular}{l c ccccccccccc}
    \toprule[0.15em]
    \textbf{Method} & \textbf{Avg.} & \makecell{\textbf{MM}\\\textbf{Bench}} & \textbf{MMStar} & \textbf{MMMU} & \textbf{OCR} & \textbf{AI2D} & \makecell{\textbf{Chart}\\\textbf{QA}} & \makecell{\textbf{Doc}\\\textbf{VQA}} & \textbf{Hallu.} & \textbf{POPE} & \makecell{\textbf{Math}\\\textbf{Vista}} & \makecell{\textbf{Real}\\\textbf{World}} \\
    \midrule
    Qwen3.5-2B & \textbf{74.7} & \textbf{79.3} & \textbf{67.1} & \textbf{55.6} & \textbf{86.9} & \textbf{79.7} & \textbf{79.2} & \textbf{93.4} & \textbf{47.7} & \textbf{88.9} & \textbf{72.0} & \textbf{72.0} \\
    GAR-Lite-2B & \underline{73.0} {\scriptsize($-1.7$)} & \underline{78.3} & \underline{66.3} & \underline{52.2} & \underline{84.5} & \underline{79.1} & \underline{72.0} & \underline{93.1} & \underline{46.5} & \underline{88.3} & \underline{71.0} & \underline{71.2} \\
    BBox-Crop-SFT-2B & 60.4 {\scriptsize($-14.3$)} & 74.2 & 51.4 & 40.0 & 69.0 & 73.4 & 40.2 & 84.1 & 40.9 & 84.2 & 42.4 & 64.4 \\
    GAR-v2-2B (teacher) & 48.1 {\scriptsize($-26.6$)} & 57.2 & 43.1 & 29.1 & 48.2 & 61.8 & 30.2 & 51.5 & 32.0 & 85.5 & 30.2 & 60.7 \\
    \midrule
    Qwen3.5-4B & \textbf{80.1} & \textbf{85.8} & \textbf{72.9} & \textbf{68.0} & \textbf{85.9} & \textbf{85.9} & \textbf{85.0} & \textbf{95.4} & \underline{59.5} & \underline{87.1} & \underline{80.0} & \textbf{75.7} \\
    GAR-Lite-4B & \underline{79.8} {\scriptsize($-0.3$)} & \underline{85.7} & \underline{72.3} & \underline{66.2} & \underline{85.2} & \underline{85.3} & \underline{84.1} & \underline{94.3} & \textbf{60.1} & \textbf{89.5} & \textbf{80.7} & \underline{74.4} \\
    GAR-v2-4B (teacher) & 59.9 {\scriptsize($-20.2$)} & 76.2 & 51.4 & 47.4 & 47.9 & 76.2 & 51.8 & 78.7 & 36.5 & 86.2 & 47.3 & 58.8 \\
    \midrule
    Qwen3.5-9B & \textbf{81.7} & \textbf{87.2} & \underline{75.4} & \textbf{71.7} & \underline{87.8} & 86.5 & \underline{86.2} & \textbf{95.8} & \underline{57.7} & \textbf{89.2} & \textbf{82.3} & \textbf{78.8} \\
    GAR-Lite-9B & \underline{81.4} {\scriptsize($-0.3$)} & \underline{86.3} & \textbf{75.5} & \underline{69.9} & \textbf{88.9} & \underline{86.6} & \textbf{86.5} & \underline{95.5} & \textbf{58.2} & \underline{89.1} & \underline{81.5} & \underline{77.7} \\
    GAR-v2-9B (teacher) & 73.1 {\scriptsize($-8.6$)} & 85.8 & 66.7 & 56.1 & 82.6 & \textbf{86.7} & 53.2 & 94.6 & 47.7 & 87.0 & 68.5 & 75.0 \\
    \bottomrule[0.15em]
    \end{tabular}}
\end{table}

\begin{figure}[!t]
    \centering
    \includegraphics[width=\figWide]{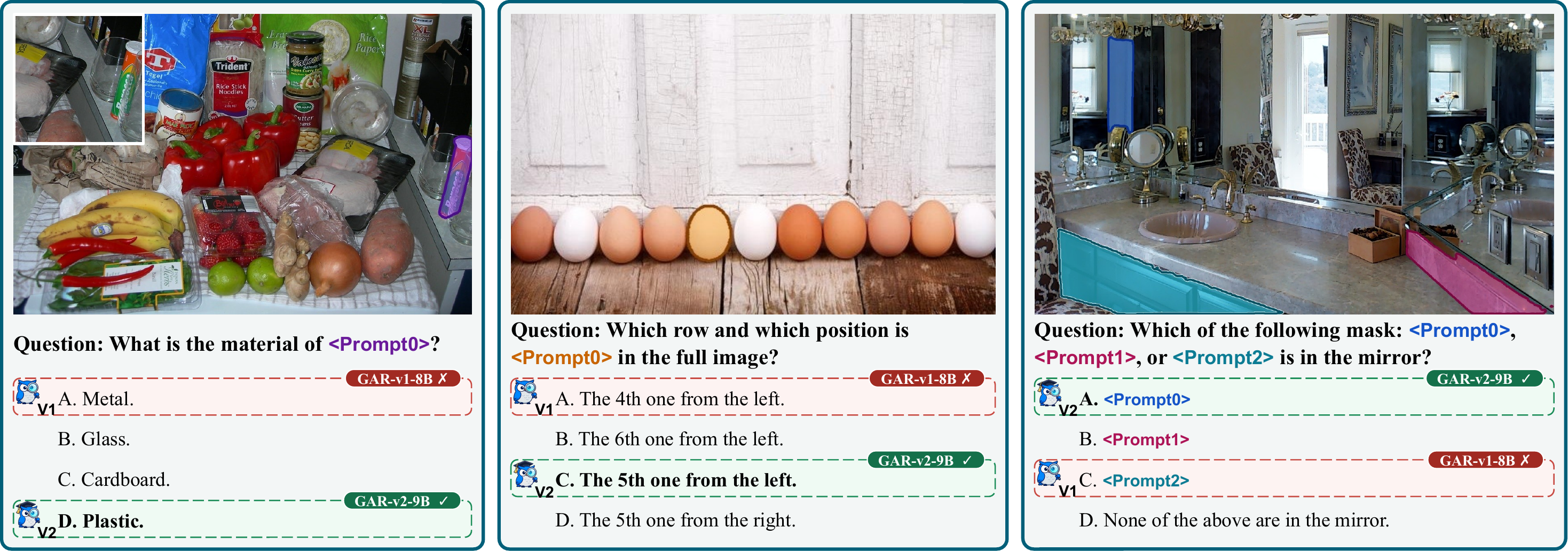}
    \caption{
    \textbf{Qualitative comparisons between GAR-v1-8B and GAR-v2-9B on GAR-Bench-VQA}, covering material recognition, spatial position reasoning, and multi-prompt mirror reflection reasoning.
    Green marks correct answers from GAR-v2-9B; red marks incorrect answers from GAR-v1-8B.
    }
    \label{fig:qual_vqa}
\end{figure}

\begin{figure}[!t]
    \centering
    \includegraphics[width=\figWide]{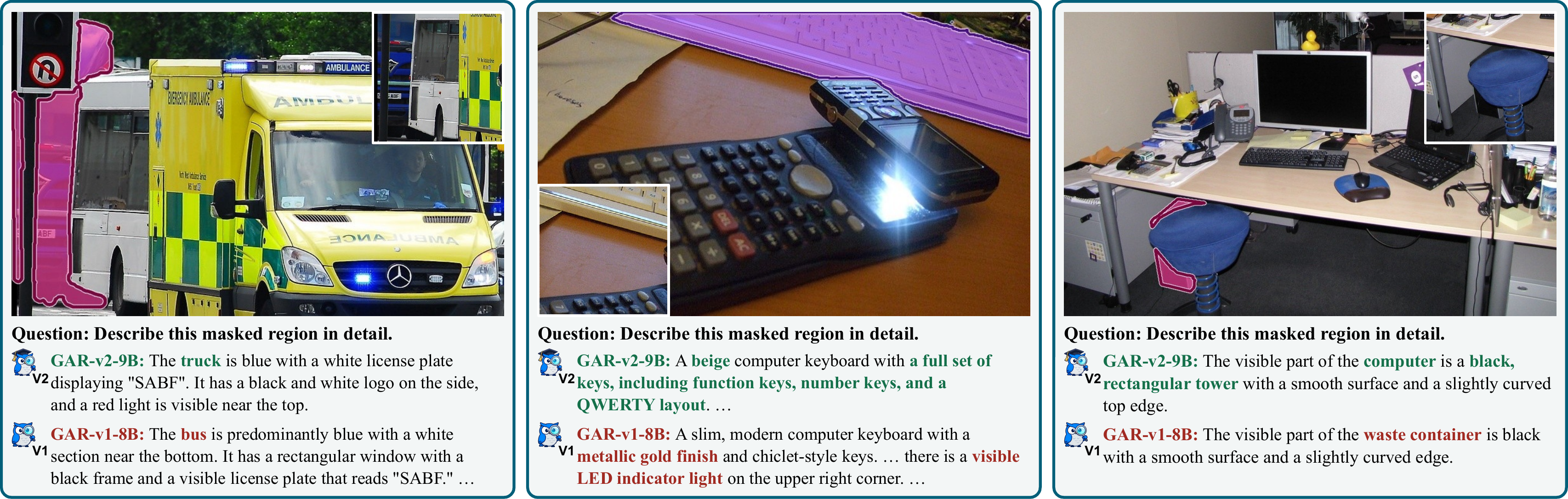}
    \caption{
    \textbf{Qualitative comparisons between GAR-v1-8B and GAR-v2-9B on detailed localized captioning.}
    Green highlights accurate object recognition and fine-grained attributes in GAR-v2-9B; red denotes category misidentifications or hallucinated details in GAR-v1-8B.
    }
    \label{fig:qual_cap}
\end{figure}

\noindent\textbf{Results on GAR-Bench-VQA.}
Tab.~\ref{tab:garbench} compares multi-region perception and reasoning on GAR-Bench-VQA.
General models like Qwen3.5-2B--27B handle isolated attributes such as Color and Material well, but struggle on context-dependent tasks like Position, Non-Entity recognition, and multi-region Relation reasoning.
By combining filtered regional captions, expanded reasoning data, and native-resolution RoI feature replay, GAR-v2 achieves the highest overall accuracy.
Even at the 2B scale, GAR-v2-2B scores 74.5 overall, surpassing GAR-v1-8B by 14.6 points, PixelRefer-7B by 11.8 points, and Gemini-2.5-Pro by 8.5 points.
GAR-v2-9B further reaches 75.0 overall and 94.1 on Relation reasoning, as illustrated in Fig.~\ref{fig:qual_vqa}.
Without architectural changes, GAR-Lite improves over its Qwen3.5 base by more than 19 points at all three scales.
Specifically, GAR-Lite-4B attains 73.1 and slightly exceeds its GAR-v2-4B teacher at 71.9, while GAR-Lite-9B achieves 74.3, within 0.7 points of GAR-v2-9B.

\begin{table}[!t]
    \centering\small
    \caption{
    Comparison on zero-shot Ferret-Bench and MDVP-Bench under unified GPT-5-mini re-evaluation.
    Conference-version results under the earlier GPT-4o judge are archived in Appendix~\ref{app:conf_ferret} (Tab.~\ref{tab:ferret_conf}).
    Bold and underlined numbers denote the best and second-best results, respectively.
    }
    \label{tab:ferret}
    \setlength{\tabcolsep}{4.5pt}
    \fitwidth{
    \begin{tabular}{l c c cccc}
    \toprule[0.15em]
    \multirow{2}{*}{\textbf{Method}} & \textbf{Ferret-Bench} & \multicolumn{5}{c}{\textbf{MDVP-Bench}} \\
    \cmidrule(lr){2-2}
    \cmidrule(lr){3-7}
    & \textbf{Refer. Desc.} & \textbf{Macro} & \textbf{Natural} & \textbf{OCR} & \textbf{Multi-Panel} & \textbf{Screenshot} \\
    \midrule
    PixelRefer-2B~\cite{yuan2025pixelrefer} & 44.4 & 101.7 & 116.0 & 104.0 & 110.2 & 87.9 \\
    PixelRefer-7B~\cite{yuan2025pixelrefer} & 44.3 & 101.1 & \textbf{138.2} & 94.5 & 116.5 & 81.5 \\
    GAR-v1-1B~\cite{wang2026gar} & \textbf{50.9} & 105.2 & 113.3 & 117.5 & 94.1 & 94.3 \\
    GAR-v1-8B~\cite{wang2026gar} & 45.2 & \underline{116.5} & 107.1 & 130.5 & 120.0 & \underline{105.3} \\
    \midrule
    GAR-v2-2B & 43.7 & 109.8 & 127.5 & 114.5 & 111.6 & 95.2 \\
    GAR-v2-4B & 45.4 & 114.7 & \underline{136.5} & 118.2 & 118.7 & 98.1 \\
    GAR-v2-9B & 41.7 & 114.4 & 130.9 & 112.2 & 116.2 & \textbf{107.4} \\
    GAR-Lite-2B & 42.5 & 110.1 & 126.6 & 130.7 & \underline{133.9} & 69.4 \\
    GAR-Lite-4B & \underline{47.2} & 114.6 & 119.4 & \underline{136.8} & 131.6 & 81.6 \\
    GAR-Lite-9B & 46.6 & \textbf{124.5} & 114.1 & \textbf{140.2} & \textbf{146.8} & 102.9 \\
    \bottomrule[0.15em]
    \end{tabular}}
\end{table}

\noindent\textbf{Results on GAR-Bench-Cap.}
Tab.~\ref{tab:ourcap} reports results on GAR-Bench-Cap under the unified GPT-5-mini judge.
Both GAR-v2 and GAR-Lite outperform all Qwen3.5 baselines and prior region experts.
Specifically, GAR-v2-4B and GAR-v2-9B both reach 75.0 overall, surpassing PixelRefer-7B by 7.8 points and GAR-v1-8B by 8.3 points.
Even without mask inputs, GAR-Lite-2B/4B/9B score 70.6, 70.1, and 70.1, respectively, beating Qwen3.5-27B by about 10 points.
Qualitative examples in Fig.~\ref{fig:qual_cap} and Appendix~\ref{app:more_qual_good} show that GAR-v2 produces more accurate object categories and finer attributes with fewer hallucinations than GAR-v1-8B.

\noindent\textbf{Results on DLC-Bench and ParaDLC.}
Tab.~\ref{tab:dlc} reports results on DLC-Bench and ParaDLC.
GAR-v2 matches or exceeds prior region specialists on both benchmarks.
Specifically, GAR-v2-4B reaches 68.3 on DLC-Bench and matches the larger PixelRefer-7B, while GAR-v2-9B scores 58.2 on ParaDLC, within 1.0 point of GAR-v1-8B.
As confirmed in Tab.~\ref{tab:ablation_v1_v2_data}, training Qwen3.5-2B on the GAR-v1 mixture yields only 64.2 on DLC-Bench, whereas the full GAR-v2 mixture recovers 3.8 points.
Using only bbox$+$crop inputs, GAR-Lite improves over the Qwen3.5 family by 11.8 to 18.0 points across all three scales on both benchmarks, and GAR-Lite-4B/9B also surpass DAM-3B.
Notably, GAR-Lite-9B achieves the highest overall score of 68.4 on DLC-Bench and reaches 58.5 on ParaDLC, slightly exceeding its GAR-v2-9B teacher on both benchmarks.

\noindent\textbf{Results on Ferret-Bench and MDVP-Bench.}
Tab.~\ref{tab:ferret} presents zero-shot results on Ferret-Bench and MDVP-Bench under unified GPT-5-mini scoring.
On Ferret-Bench, GAR-v2 scores between 41.7 and 45.4 and trails GAR-v1-1B at 50.9, mainly due to SAM box-to-mask conversion noise and style mismatch with the short references.
In contrast, GAR-Lite-4B and GAR-Lite-9B reach 47.2 and 46.6, respectively, avoiding this conversion step and outperforming all GAR-v2 scales as well as GAR-v1-8B at 45.2.
On MDVP-Bench, both GAR-v2 and GAR-Lite surpass PixelRefer, and GAR-Lite-9B achieves the best Macro score of 124.5, exceeding GAR-v1-8B by 8.0 points.
Comparing the sub-domains reveals a clear modality split.
Mask-based GAR-v2 performs better on natural scenes with irregular object boundaries, reaching up to 136.5 on \textit{Natural}.
Box-prompted GAR-Lite excels on layout-heavy domains, reaching up to 140.2 on \textit{OCR} and 146.8 on \textit{Multi-Panel}.
Directly using bbox$+$crop inputs avoids SAM boundary distortion on these rectangular regions.

\noindent\textbf{General Multimodal Capability.}
A central goal of GAR-Lite is to learn regional understanding while retaining the general multimodal skills of the base MLLM.
Tab.~\ref{tab:general} shows that applying full-parameter SFT directly to regional inputs leads to severe catastrophic forgetting at every model scale.
With binary mask inputs, GAR-v2-2B, GAR-v2-4B, and GAR-v2-9B lose 26.6, 20.2, and 8.6 points on average, respectively.
With the same bbox-only and bbox$+$crop inputs as our student, BBox-Crop-SFT-2B still drops 14.3 points.
The steepest declines occur in OCR, chart and document understanding, and mathematical reasoning: even GAR-v2-9B drops 33.0 points on ChartQA, 15.6 on MMMU, and 13.8 on MathVista.
In contrast, our dual-teacher OPD largely prevents this forgetting across all scales.
GAR-Lite-2B maintains an average score of 73.0, only 1.7 points below Qwen3.5-2B, while outperforming BBox-Crop-SFT-2B by 12.6 points and GAR-v2-2B by 24.9 points.
GAR-Lite-4B reaches 79.8, within 0.3 points of Qwen3.5-4B, and exceeds the base model on HallusionBench, POPE, and MathVista.
GAR-Lite-9B reaches 81.4, only 0.3 points below Qwen3.5-9B and 8.3 points above GAR-v2-9B, while surpassing the base model on MMStar, OCRBench, ChartQA, and HallusionBench.

\subsection{Ablation Studies}
\label{sec:ablation}

\noindent
\textbf{Effectiveness of Caption Filtering and GAR-v2 Data Mixture.}
Tabs.~\ref{tab:ablation_filter_dam} and~\ref{tab:ablation_v1_v2_data} ablate our data curation pipeline on Qwen3.5-2B.
On DAM, Multi-View Caption Filtering removes 40.8\% of raw samples, shrinking the corpus from 1.46M to 862K.
This filtered subset outperforms the full raw corpus by 4.2 points on DLC-Bench and 1.7 points on ParaDLC, and also exceeds a size-matched 862K random subset by 3.5 and 0.5 points, respectively.
Together with the $+12.4\%$ strict clean-rate gain in our blind human audit in Sec.~\ref{sec:gar_v2} and Appendix~\ref{app:audit_details}, these gains stem from higher caption quality rather than smaller data size.
In Tab.~\ref{tab:ablation_v1_v2_data}, replacing raw GAR-v1 captions with filtered data and expanded reasoning boosts DLC-Bench by 3.8 points, GAR-Bench-VQA by 2.6 points, and GAR-Bench-Cap by 10.8 points.

\begin{table}[!t]
    \centering\small
    \caption{
    Ablation on caption quality filtering on the DAM-only caption model (Qwen3.5-2B) across DLC-Bench and ParaDLC (\%).
    }
    \label{tab:ablation_filter_dam}
    \setlength{\tabcolsep}{5.0pt}
    \fitwidth{
    \begin{tabular}{l l ccc ccc}
    \toprule[0.15em]
    \multirow{2}{*}{\textbf{Setting}} & \multirow{2}{*}{\textbf{Data (\#Samples)}} & \multicolumn{3}{c}{\textbf{DLC-Bench}} & \multicolumn{3}{c}{\textbf{ParaDLC}} \\
    \cmidrule(lr){3-5}
    \cmidrule(lr){6-8}
    & & \textbf{Avg.} & \textbf{Pos.} & \textbf{Neg.} & \textbf{Avg.} & \textbf{Pos.} & \textbf{Neg.} \\
    \midrule
    Raw DAM & 1.46M DAM & 61.0 & 41.9 & 80.2 & 55.0 & 25.8 & 84.2 \\
    Random DAM & 862K Random DAM & 61.7 & 41.7 & 81.6 & 56.2 & 25.7 & 86.7 \\
    Filtered DAM & 862K Filtered DAM & \textbf{65.2} & \textbf{46.0} & \textbf{84.4} & \textbf{56.7} & \textbf{26.4} & \textbf{87.1} \\
    \bottomrule[0.15em]
    \end{tabular}}
\end{table}

\begin{table}[!t]
    \centering\small
    \caption{
    Controlled comparison between GAR-v1 and GAR-v2 training mixtures on the same Qwen3.5-2B backbone, measuring the combined effect of filtered captions and expanded reasoning data (\%).
    }
    \label{tab:ablation_v1_v2_data}
    \setlength{\tabcolsep}{5.0pt}
    \fitwidth{
    \begin{tabular}{l l ccc c cc}
    \toprule[0.15em]
    \multirow{2}{*}{\textbf{Setting}} & \multirow{2}{*}{\textbf{Data (\#Samples)}} & \multicolumn{3}{c}{\textbf{DLC-Bench}} & \multirow{2}{*}{\textbf{ParaDLC}} & \multicolumn{2}{c}{\textbf{GAR-Bench}} \\
    \cmidrule(lr){3-5}
    \cmidrule(lr){7-8}
    & & \textbf{Avg.} & \textbf{Pos.} & \textbf{Neg.} & & \textbf{VQA} & \textbf{Cap} \\
    \midrule
    GAR-v2-2B (v1 data) & 2.39M v1 mixture & 64.2 & 45.9 & 82.4 & 57.7 & 71.9 & 63.2 \\
    GAR-v2-2B (v2 data) & 2.00M v2 mixture & \textbf{68.0} & \textbf{49.1} & \textbf{87.0} & \textbf{57.8} & \textbf{74.5} & \textbf{74.0} \\
    \bottomrule[0.15em]
    \end{tabular}}
\end{table}

\noindent
\textbf{Region Input Bottleneck Diagnosis.}
Tab.~\ref{tab:ablation_input_diag} diagnoses native region inputs on zero-shot Qwen3.5-2B on DLC-Bench.
Without object category hints, \textit{BBox} achieves only 75\% target recognition and 41.5 overall score, whereas adding a local crop under \textit{Image + Crop} lifts recognition to 93\% and the score to 58.6.
Once ground-truth categories are given under \textit{w/ GT Category}, \textit{BBox} jumps to 67.3 with 98\% recognition, nearly matching crop-based inputs at 69.2--69.3.
Thus, standard box-prompted MLLMs are bottlenecked primarily by local foreground recognition rather than caption generation.

\begin{table}[!t]
    \centering\small
    \caption{
    Diagnostic study of native region input formats on zero-shot Qwen3.5-2B on DLC-Bench without and with ground-truth (GT) object categories.
    \textit{Rec.\ (\%)} denotes target-object category recognition rate over the 100 DLC-Bench regions.
    }
    \label{tab:ablation_input_diag}
    \setlength{\tabcolsep}{6.0pt}
    \fitwidth{
    \begin{tabular}{l cc cc}
    \toprule[0.15em]
    \multirow{2}{*}{\textbf{Input Format}} & \multicolumn{2}{c}{\textbf{w/o Category}} & \multicolumn{2}{c}{\textbf{w/ GT Category}} \\
    \cmidrule(lr){2-3}
    \cmidrule(lr){4-5}
    & \textbf{Avg.} & \textbf{Rec. (\%)} & \textbf{Avg.} & \textbf{Rec. (\%)} \\
    \midrule
    BBox & 41.5 & 75 & 67.3 & 98 \\
    Outline & 41.0 & 71 & 65.3 & 99 \\
    Mask Overlay & 26.2 & 57 & 65.0 & 99 \\
    Crop Only & 52.7 & 81 & \textbf{69.3} & 99 \\
    Image + Crop & \textbf{58.6} & \textbf{93} & 69.2 & 99 \\
    \bottomrule[0.15em]
    \end{tabular}}
\end{table}

\noindent
\textbf{Capability Transfer Paradigm Comparison.}
Tab.~\ref{tab:ablation_opd_paradigm} compares training paradigms on the original Qwen3.5-4B student under the same input protocol, yielding three findings.
First, region-only tuning and offline replay fail to balance both goals.
Region-only full SFT, rank-16 LoRA, and single-teacher OPD reduce the 11-benchmark general average by 6.2, 4.8, and 6.6 points, respectively.
Offline cold-start replay restores general accuracy to 79.3, but lags behind on regional tasks.
Second, dual-teacher OPD resolves this trade-off.
Starting directly from the base model raises regional accuracy while keeping the general average at 80.6.
Adding cold-start initialization in GAR-Lite-4B lifts all four regional benchmarks further with only a 0.3-point general drop to 79.8.
Third, forward KL outperforms reverse KL on all three captioning benchmarks by preserving broader descriptive coverage, whereas reverse KL favors multiple-choice VQA at 74.5 by concentrating on sharp modes.

\begin{table}[!t]
    \centering\small
    \caption{
    Comparison of capability transfer paradigms on the original Qwen3.5-4B under the same student input protocol (\%).
    }
    \label{tab:ablation_opd_paradigm}
    \setlength{\tabcolsep}{4.5pt}
    \fitwidth{
    \begin{tabular}{l c cccc c}
    \toprule[0.15em]
    \textbf{Method} & \textbf{Data} & \textbf{VQA} & \textbf{Cap} & \textbf{DLC} & \textbf{ParaDLC} & \textbf{11-General Avg.} \\
    \midrule
    Qwen3.5-4B (Base) & -- & 53.8 & 52.5 & 47.5 & 44.6 & 80.1 \\
    \midrule
    Region Full SFT & 60K Reg & 70.0 & 69.1 & 61.8 & 57.0 & 73.9 {\scriptsize($-6.2$)} \\
    LoRA ($r=16$, Region-only) & 60K Reg & 67.7 & 68.1 & 62.7 & \textbf{58.0} & 75.3 {\scriptsize($-4.8$)} \\
    \midrule
    Cold-Start SFT (Offline Replay) & 60K+30K & 68.6 & 68.6 & 61.8 & 57.4 & 79.3 {\scriptsize($-0.8$)} \\
    Single-Teacher OPD (Region-only) & 90K Reg & 72.2 & \textbf{70.6} & 64.2 & 56.8 & 73.5 {\scriptsize($-6.6$)} \\
    w/o Cold-Start OPD (Forward KL) & 60K+30K & 72.9 & 69.6 & 64.1 & 57.3 & \textbf{80.6} {\scriptsize($+0.5$)} \\
    w/ Cold-Start OPD (Reverse KL) & 60K+30K & \textbf{74.5} & 69.1 & 64.3 & 57.6 & 79.7 {\scriptsize($-0.4$)} \\
    w/ Cold-Start OPD (GAR-Lite-4B) & 60K+30K & 73.1 & 70.1 & \textbf{65.5} & \textbf{58.0} & 79.8 {\scriptsize($-0.3$)} \\
    \bottomrule[0.15em]
    \end{tabular}}
\end{table}

\noindent
\textbf{Student Regional Input Protocol for Dual-Teacher OPD.}
Tab.~\ref{tab:ablation_opd_input} ablates the single-region detailed-captioning input during 2B dual-teacher OPD, keeping all multi-region prompts bbox-only.
Using bbox-only alone preserves general accuracy at 74.7, but limits DLC-Bench to 52.1.
Always appending a crop boosts DLC-Bench to 63.8, yet degrades GAR-Bench-VQA to 54.2 and GAR-Bench-Cap to 39.7 due to crop over-reliance.
Mixing bbox-only and bbox$+$crop evenly resolves this trade-off, achieving the best GAR-Bench-VQA, GAR-Bench-Cap, and ParaDLC scores while keeping strong DLC-Bench and general accuracy.

\begin{table}[!t]
    \centering\small
    \caption{
    Ablation on student input protocols for single-region detailed captioning under 2B dual-teacher OPD (\%).
    All runs use 60K regional and 30K general prompts, with 100\% bbox-only inputs for multi-region tasks.
    }
    \label{tab:ablation_opd_input}
    \setlength{\tabcolsep}{4.5pt}
    \fitwidth{
    \begin{tabular}{l c cccc c}
    \toprule[0.15em]
    \textbf{Detailed-Caption Input} & \textbf{Multi-Region Input} & \textbf{VQA} & \textbf{Cap} & \textbf{DLC} & \textbf{ParaDLC} & \textbf{11-General Avg.} \\
    \midrule
    100\% BBox & 100\% BBox & 63.7 & 64.2 & 52.1 & 53.4 & \textbf{74.7} {\scriptsize($0.0$)} \\
    100\% BBox+Crop & 100\% BBox & 54.2 & 39.7 & \textbf{63.8} & 56.9 & 72.8 {\scriptsize($-1.9$)} \\
    50/50 Mix (GAR-Lite-2B) & 100\% BBox & \textbf{67.7} & \textbf{70.6} & 61.7 & \textbf{58.5} & 73.0 {\scriptsize($-1.7$)} \\
    \bottomrule[0.15em]
    \end{tabular}}
\end{table}

\enlargethispage{2\baselineskip}
\section{Conclusion}
\label{sec:conclusion}

In this paper, we extend Grasp Any Region to develop both a stronger mask-based region expert and a deployable general-purpose MLLM.
First, we propose Multi-View Caption Filtering to purify noisy regional captions without text rewriting, and combine the filtered data with expanded reasoning supervision to train \textbf{GAR-v2} on Qwen3.5 at 2B, 4B, and 9B scales.
Across six regional benchmarks, GAR-v2 improves multi-region perception, relational reasoning, and detailed localized captioning over GAR-v1 and prior region specialists.
Second, we transfer these mask-grounded capabilities into an original Qwen3.5 model, \textbf{GAR-Lite}, through privileged dual-teacher on-policy distillation.
Using only native bounding-box and optional crop inputs, GAR-Lite keeps the original architecture intact and runs directly on standard vLLM.
Experiments show that GAR-Lite closely matches its GAR-v2 teacher on regional tasks while largely preserving Qwen3.5's general multimodal performance across 11 benchmarks.


\clearpage
\bibliographystyle{plainnat}
\setlength{\bibhang}{0pt}
\setlength{\bibindent}{0pt}
\bibliography{IEEEabrv,main}

@String(PAMI        = {IEEE Trans. Pattern Anal. Mach. Intell.})

@String(IJCV        = {Int. J. Comput. Vis.})

@String(CVPR        = {Proc. IEEE/CVF Conf. Comput. Vis. Pattern Recognit. (CVPR)})

@String(ICCV        = {Proc. IEEE/CVF Int. Conf. Comput. Vis. (ICCV)})

@String(ECCV        = {Proc. Eur. Conf. Comput. Vis. (ECCV)})

@String(NeurIPS     = {Proc. Adv. Neural Inf. Process. Syst. (NeurIPS)})

@String(ICLR        = {Proc. Int. Conf. Learn. Represent. (ICLR)})

@String(AAAI        = {Proc. AAAI Conf. Artif. Intell. (AAAI)})

@String(WACV        = {Proc. IEEE/CVF Winter Conf. Appl. Comput. Vis. (WACV)})

@String(ACMMM       = {Proc. ACM Int. Conf. Multimedia (ACM MM)})

@String(EMNLP       = {Proc. Conf. Empir. Methods Nat. Lang. Process. (EMNLP)})

@String(ACLFindings = {Findings Assoc. Comput. Linguist. (ACL)})

@String(SOSP        = {Proc. ACM SIGOPS Symp. Oper. Syst. Princ. (SOSP)})

@String(EuroSys     = {Proc. Eur. Conf. Comput. Syst. (EuroSys)})

@String(TMLR        = {Trans. Mach. Learn. Res. (TMLR)})

@String(SCIS        = {Sci. China Inf. Sci.})

@String(NeuralNetw  = {Neural Netw.})

@inproceedings{wang2025ross,
  title={Reconstructive Visual Instruction Tuning},
  author={Wang, Haochen and Zheng, Anlin and Zhao, Yucheng and Wang, Tiancai and Ge, Zheng and Zhang, Xiangyu and Zhang, Zhaoxiang},
  booktitle=ICLR,
  year={2025}
}

@inproceedings{wang2025ross3d,
  title={{Ross3D}: Reconstructive Visual Instruction Tuning with {3D}-Awareness},
  author={Wang, Haochen and Zhao, Yucheng and Wang, Tiancai and Fan, Haoqiang and Zhang, Xiangyu and Zhang, Zhaoxiang},
  booktitle=ICCV,
  year={2025}
}

@misc{bai2025qwen25vl,
  title={{Qwen2.5-VL} Technical Report},
  author={Bai, Shuai and Chen, Keqin and Liu, Xuejing and Wang, Jialin and Ge, Wenbin and Song, Sibo and Dang, Kai and Wang, Peng and Wang, Shijie and Tang, Jun and others},
  year={2025},
  note={arXiv:2502.13923}
}

@misc{chen2023shikra,
  title={Shikra: Unleashing Multimodal {LLM}'s Referential Dialogue Magic},
  author={Chen, Keqin and Zhang, Zhao and Zeng, Weili and Zhang, Richong and Zhu, Feng and Zhao, Rui},
  year={2023},
  note={arXiv:2306.15195}
}

@inproceedings{guo2024regiongpt,
  title={{RegionGPT}: Towards Region Understanding Vision Language Model},
  author={Guo, Qiushan and De Mello, Shalini and Yin, Hongxu and Byeon, Wonmin and Cheung, Ka Chun and Yu, Yizhou and Luo, Ping and Liu, Sifei},
  booktitle=CVPR,
  pages={13796--13806},
  year={2024}
}

@article{krishna2017visual,
  title={{Visual Genome}: Connecting Language and Vision Using Crowdsourced Dense Image Annotations},
  author={Krishna, Ranjay and Zhu, Yuke and Groth, Oliver and Johnson, Justin and Hata, Kenji and Kravitz, Joshua and Chen, Stephanie and Kalantidis, Yannis and Li, Li-Jia and Shamma, David A. and others},
  journal=IJCV,
  volume={123},
  number={1},
  pages={32--73},
  year={2017}
}

@inproceedings{kwon2023vllm,
  title={Efficient Memory Management for Large Language Model Serving with {PagedAttention}},
  author={Kwon, Woosuk and Li, Zhuohan and Zhuang, Siyuan and Sheng, Ying and Zheng, Lianmin and Yu, Cody Hao and Gonzalez, Joseph E. and Zhang, Hao and Stoica, Ion},
  booktitle=SOSP,
  year={2023}
}

@article{li2024llavaov,
  title={{LLaVA-OneVision}: Easy Visual Task Transfer},
  author={Li, Bo and Zhang, Yuanhan and Guo, Dong and Zhang, Renrui and Li, Feng and Zhang, Hao and Zhang, Kaichen and Zhang, Peiyuan and Li, Yanwei and Liu, Ziwei and Li, Chunyuan},
  journal=TMLR,
  year={2025}
}

@misc{li2025denseworld,
  title={{DenseWorld-1M}: Towards Detailed Dense Grounded Caption in the Real World},
  author={Li, Xiangtai and Zhang, Tao and Li, Yanwei and Yuan, Haobo and Chen, Shihao and Zhou, Yikang and Meng, Jiahao and Sun, Yueyi and Xu, Shilin and Qi, Lu and others},
  year={2025},
  note={arXiv:2506.24102}
}

@inproceedings{lian2025describe,
  title={{Describe Anything}: Detailed Localized Image and Video Captioning},
  author={Lian, Long and Ding, Yifan and Ge, Yunhao and Liu, Sifei and Mao, Hanzi and Li, Boyi and Pavone, Marco and Liu, Ming-Yu and Darrell, Trevor and Yala, Adam and Cui, Yin},
  booktitle=ICCV,
  year={2025}
}

@inproceedings{lin2014microsoft,
  title={Microsoft {COCO}: Common Objects in Context},
  author={Lin, Tsung-Yi and Maire, Michael and Belongie, Serge and Hays, James and Perona, Pietro and Ramanan, Deva and Doll{\'a}r, Piotr and Zitnick, C. Lawrence},
  booktitle=ECCV,
  pages={740--755},
  year={2014}
}

@inproceedings{lin2025perceive,
  title={{Perceive Anything}: Recognize, Explain, Caption, and Segment Anything in Images and Videos},
  author={Lin, Weifeng and Wei, Xinyu and An, Ruichuan and Ren, Tianhe and Chen, Tingwei and Zhang, Renrui and Guo, Ziyu and Zhang, Wentao and Zhang, Lei and Li, Hongsheng},
  booktitle=NeurIPS,
  year={2025}
}

@inproceedings{liu2023llava,
  title={Visual Instruction Tuning},
  author={Liu, Haotian and Li, Chunyuan and Wu, Qingyang and Lee, Yong Jae},
  booktitle=NeurIPS,
  volume={36},
  pages={34892--34916},
  year={2023}
}

@inproceedings{rasheed2024glamm,
  title={{GLaMM}: Pixel Grounding Large Multimodal Model},
  author={Rasheed, Hanoona and Maaz, Muhammad and Shaji, Sahal and Shaker, Abdelrahman and Khan, Salman and Cholakkal, Hisham and Anwer, Rao M. and Xing, Eric and Yang, Ming-Hsuan and Khan, Fahad S.},
  booktitle=CVPR,
  pages={13009--13018},
  year={2024}
}

@misc{yang2023setofmask,
  title={{Set-of-Mark} Prompting Unleashes Extraordinary Visual Grounding in {GPT-4V}},
  author={Yang, Jianwei and Zhang, Hao and Li, Feng and Zou, Xueyan and Li, Chunyuan and Gao, Jianfeng},
  year={2023},
  note={arXiv:2310.11441}
}

@inproceedings{you2023ferret,
  title={Ferret: Refer and Ground Anything Anywhere at Any Granularity},
  author={You, Haoxuan and Zhang, Haotian and Gan, Zhe and Du, Xianzhi and Zhang, Bowen and Wang, Zirui and Cao, Liangliang and Chang, Shih-Fu and Yang, Yinfei},
  booktitle=ICLR,
  year={2024}
}

@inproceedings{yuan2024osprey,
  title={Osprey: Pixel Understanding with Visual Instruction Tuning},
  author={Yuan, Yuqian and Li, Wentong and Liu, Jian and Tang, Dongqi and Luo, Xinjie and Qin, Chi and Zhang, Lei and Zhu, Jianke},
  booktitle=CVPR,
  pages={28202--28211},
  year={2024}
}

@inproceedings{zhang2024gpt4roi,
  title={{GPT4RoI}: Instruction Tuning Large Language Model on Region-of-Interest},
  author={Zhang, Shilong and Sun, Peize and Chen, Shoufa and Xiao, Min and Shao, Wenqi and Zhang, Wenwei and Liu, Yu and Chen, Kai and Luo, Ping},
  booktitle=ECCV,
  pages={52--70},
  year={2024}
}

@misc{zhu2025internvl3,
  title={{InternVL3}: Exploring Advanced Training and Test-Time Recipes for Open-Source Multimodal Models},
  author={Zhu, Jinguo and Wang, Weiyun and Chen, Zhe and Liu, Zhaoyang and Ye, Shenglong and Gu, Lixin and Tian, Hao and Duan, Yuchen and Su, Weijie and Shao, Jie and others},
  year={2025},
  note={arXiv:2504.10479}
}

@misc{qwen2026qwen35,
  title={{Qwen3.5}: Towards Native Multimodal Agents},
  author={{Qwen Team}},
  howpublished={Technical Release},
  year={2026}
}

@inproceedings{wang2026gar,
  title={{Grasp Any Region}: Towards Precise, Contextual Pixel Understanding for Multimodal {LLMs}},
  author={Wang, Haochen and Wang, Yuhao and Zhang, Tao and Zhou, Yikang and Li, Yanwei and Wang, Jiacong and Zheng, Jiani and Tian, Ye and Meng, Jiahao and Huang, Zilong and Mai, Guangcan and Wang, Anran and Tong, Yunhai and Wang, Zhuochen and Li, Xiangtai and Zhang, Zhaoxiang},
  booktitle=ICLR,
  year={2026}
}

@inproceedings{zhou2026samtok,
  title={{SAMTok}: Representing Any Mask with Two Words},
  author={Zhou, Yikang and Zhang, Tao and Gong, Dengxian and Wu, Yuanzheng and Tian, Ye and Wang, Haochen and Yuan, Haobo and Wang, Jiacong and Qi, Lu and Fei, Hao and Wang, Anran and Wang, Zhuochen and Wang, Yujing and Chen, Cheng and Ji, Shunping and Li, Xiangtai},
  booktitle=CVPR,
  year={2026}
}

@misc{zhang2026cyclegrpo,
  title={Actor as Its Own Critic: Unifying Region Understanding and Localization via {CycleGRPO}},
  author={Zhang, Xin and Wang, Haochen and Zhou, Yikang and Li, Jason and Tan, Robby T.},
  year={2026},
  note={arXiv:2607.11581}
}

@misc{xiao2026pixvl,
  title={{PixVL}: Self-Supervised Training of Pixel-Level {MLLMs} via a Unified Mask--Text Consistency Cycle},
  author={Xiao, Yicheng and Ma, Haoxuan and Li, Caorui and Wu, Yucheng and Wang, Weijie and Wang, Haoxiao and Chen, Shuang and Yang, Fan and Guo, Haiyun and Wang, Jinqiao},
  year={2026},
  note={arXiv:2608.01354}
}

@misc{sun2026perceptiondlm,
  title={{PerceptionDLM}: Parallel Region Perception with Multimodal Diffusion Language Models},
  author={Sun, Yueyi and Wang, Yuhao and Li, Jason and Tian, Ye and Zhang, Tao and Mai, Jacky and Wang, Yihan and Wang, Haochen and Bai, Jinbin and Yang, Ling and Tong, Yunhai},
  year={2026},
  note={arXiv:2606.19534}
}

@misc{lim2025ureca,
  title={{URECA}: Unique Region Caption Anything},
  author={Lim, Sangbeom and Kim, Junwan and Yoon, Heeji and Jung, Jaewoo and Kim, Seungryong},
  year={2025},
  note={arXiv:2504.05305}
}

@misc{liu2026motionatlas,
  title={{MotionAtlas}: Detailed Region Captioning for Motion-Centric Videos},
  author={Liu, Weisong and Wang, Haochen and Gao, Kuan and Wang, Yuhao and Zhou, Yikang and Ren, Zhongwei and Mai, Jacky and Wang, Anna and Li, Yanwei and Li, Jason and Zhang, Zhaoxiang},
  year={2026},
  note={arXiv:2606.29531}
}

@inproceedings{agarwal2024gkd,
  title={On-Policy Distillation of Language Models: Learning from Self-Generated Mistakes},
  author={Agarwal, Rishabh and Vieillard, Nino and Zhou, Yongchao and Stanczyk, Piotr and Ramos, Sabela and Geist, Matthieu and Bachem, Olivier},
  booktitle=ICLR,
  year={2024}
}

@misc{ma2026mopd,
  title={{MOPD}: Multi-Teacher On-Policy Distillation for Capability Integration in {LLM} Post-Training},
  author={Ma, Wenhan and Wei, Jianyu and Zhao, Liang and Zhang, Hailin and Xiao, Bangjun and Li, Lei and Yang, Qibin and Gao, Bofei and Wang, Yudong and Li, Rang and Dong, Jinhao and Sui, Zhifang and Luo, Fuli},
  year={2026},
  note={arXiv:2606.30406}
}

@misc{gao2026openmopd,
  title={{Open-MOPD}: Diagnosing and Fixing Capability Imbalance in Multi-Teacher On-Policy Distillation},
  author={Gao, Huan-Ang and Chi, Haohan and Yan, Yong and Feng, Shiyuan and Wu, Hanlin and Jiang, Zheng and He, Bingxiang and Ma, Wei-Ying and Zhang, Ya-Qin and Zhou, Hao},
  year={2026},
  note={arXiv:2608.19098}
}

@misc{liu2026pmopd,
  title={{PMOPD}: Task Ordering, Cycling, and Parameter-Update Subspace Protection in Multi-Teacher On-Policy Distillation},
  author={Liu, Youzhi and Zheng, Ruobing and Tong, Boyuan and Li, Tianqi and Li, Pingqi and Bi, Hanbo and Yuan, Yi and Chen, Jingdong},
  year={2026},
  note={arXiv:2609.34605}
}

@misc{yin2026hopd,
  title={{H-OPD}: Confidence Aware Heterogeneous Multi-Teacher Multimodal On-Policy Distillation},
  author={Yin, Qixiang and Yao, Huanjin and Cai, Yuchen and Chen, Jianghao and Wang, Ziyi and Yang, Min and Su, Fei and Zhao, Zhicheng},
  year={2026},
  note={arXiv:2607.02592}
}

@misc{liu2026sopd,
  title={Is Better Teacher Supervision Enough? {U}nlocking Student-Side Learning in Multimodal On-Policy Distillation},
  author={Liu, Siyuan and Tian, Kanghui and Duan, Yue and He, Yutao and Yang, Shangdong and Zhang, Jian and Shi, Yinghuan},
  year={2026},
  note={arXiv:2609.39120}
}

@misc{huang2026pvd,
  title={Progressive-View On-Policy Distillation for Regional-to-Global Transfer in Multimodal {LLMs}},
  author={Huang, Shanfeng and Fang, Zhou and Xiao, Song and Du, Hai},
  year={2026},
  note={arXiv:2609.32333}
}

@misc{yuan2026visionopd,
  title={{Vision-OPD}: Learning to See Fine Details for Multimodal {LLMs} via On-Policy Self-Distillation},
  author={Yuan, Qianhao and Lou, Jie and Yu, Xing and Lin, Hongyu and Sun, Le and Han, Xianpei and Lu, Yaojie},
  year={2026},
  note={arXiv:2605.18740}
}

@misc{zhu2026gradients,
  title={From Gradients to Capabilities: Understanding Multi-Teacher On-Policy Distillation},
  author={Zhu, Siqi and Huang, Suozhi and Zhang, Kaixuan and Yang, Yuheng and Jin, Zhanyang and Sun, Yihang and You, Jiaxuan},
  year={2026},
  note={arXiv:2610.02179}
}

@misc{xiaomi2026mimov2flash,
  title={{MiMo-V2-Flash} Technical Report},
  author={{Xiaomi LLM-Core Team}},
  year={2026},
  note={arXiv:2601.02780}
}

@misc{chen2026camopd,
  title={Counteraction-Aware Multi-Teacher On-Policy Distillation for General Capability Recovery with Domain Preservation},
  author={Chen, Tianlei and Ou, Jiao and Liu, Ziyuan and Tang, Ruiming and Liang, Jian and Li, Han},
  year={2026},
  note={arXiv:2605.27115}
}

@misc{kim2026immopd,
  title={No Pain, More Gain: Iterative Merging for Effective Multi-Teacher On-Policy Distillation},
  author={Kim, Seonghyeon and Jang, Chaeyun and Lee, Noah and Kim, Boseop and Lee, Juho},
  year={2026},
  note={arXiv:2609.34745}
}

@inproceedings{he2017mask,
  title={{Mask R-CNN}},
  author={He, Kaiming and Gkioxari, Georgia and Doll{\'a}r, Piotr and Girshick, Ross},
  booktitle=ICCV,
  pages={2961--2969},
  year={2017}
}

@inproceedings{sun2024alpha,
  title={{Alpha-CLIP}: A {CLIP} Model Focusing on Wherever You Want},
  author={Sun, Zeyi and Fang, Ye and Wu, Tong and Zhang, Pan and Zang, Yuhang and Kong, Shu and Xiong, Yuanjun and Lin, Dahua and Wang, Jiaqi},
  booktitle=CVPR,
  pages={13019--13029},
  year={2024}
}

@inproceedings{deng2009imagenet,
  title={{ImageNet}: A Large-Scale Hierarchical Image Database},
  author={Deng, Jia and Dong, Wei and Socher, Richard and Li, Li-Jia and Li, Kai and Fei-Fei, Li},
  booktitle=CVPR,
  pages={248--255},
  year={2009}
}

@misc{team2024qwen25,
  title={{Qwen2.5} Technical Report},
  author={{Qwen Team}},
  year={2024},
  note={arXiv:2412.15115}
}

@inproceedings{yang2022panoptic,
  title={Panoptic Scene Graph Generation},
  author={Yang, Jingkang and Ang, Yi Zhe and Guo, Zujin and Zhou, Kaiyang and Zhang, Wayne and Liu, Ziwei},
  booktitle=ECCV,
  pages={178--196},
  year={2022}
}

@inproceedings{lin2025draw,
  title={{Draw-and-Understand}: Leveraging Visual Prompts to Enable {MLLMs} to Comprehend What You Want},
  author={Lin, Weifeng and Wei, Xinyu and An, Ruichuan and Gao, Peng and Zou, Bocheng and Luo, Yulin and Huang, Siyuan and Zhang, Shanghang and Li, Hongsheng},
  booktitle=ICLR,
  year={2025}
}

@inproceedings{kirillov2023segment,
  title={{Segment Anything}},
  author={Kirillov, Alexander and Mintun, Eric and Ravi, Nikhila and Mao, Hanzi and Rolland, Chloe and Gustafson, Laura and Xiao, Tete and Whitehead, Spencer and Berg, Alexander C. and Lo, Wan-Yen and others},
  booktitle=ICCV,
  pages={4015--4026},
  year={2023}
}

@misc{gpt4o,
  title={{GPT-4o} System Card},
  author={{OpenAI}},
  year={2024},
  note={arXiv:2410.21276}
}

@misc{o3,
  title={{OpenAI o3 and o4-mini} System Card},
  author={{OpenAI}},
  howpublished={Technical Report},
  year={2025}
}

@misc{gpt5mini,
  title={{GPT-5} System Card},
  author={{OpenAI}},
  howpublished={Technical Report},
  year={2025}
}

@misc{gpt55,
  title={{GPT-5.5} System Card},
  author={{OpenAI}},
  howpublished={Technical Report},
  year={2026}
}

@misc{gemini-2.5-pro,
  title={{Gemini 2.5}: Pushing the Frontier with Advanced Reasoning, Multimodality, Long Context, and Next Generation Agentic Capabilities},
  author={{Google DeepMind}},
  year={2025},
  note={arXiv:2507.06261}
}

@misc{gemini38flash,
  title={{Gemini 3.8 Flash}},
  author={{Google DeepMind}},
  howpublished={Technical Release},
  year={2026}
}

@misc{grattafiori2024llama3,
  title={The {Llama 3} Herd of Models},
  author={Grattafiori, Aaron and Dubey, Abhimanyu and Jauhri, Abhinav and Pandey, Abhinav and Kadian, Abhishek and Al-Dahle, Ahmad and Letman, Aiesha and Mathur, Akhil and Schelten, Alan and Vaughan, Alex and others},
  year={2024},
  note={arXiv:2407.21783}
}

@inproceedings{sheng2024verl,
  title={{HybridFlow}: A Flexible and Efficient {RLHF} Framework},
  author={Sheng, Guangming and Zhang, Chi and Ye, Zilingfeng and Wu, Xibin and Zhang, Wang and Zhang, Ru and Peng, Yanghua and Lin, Haibin and Wu, Chuan},
  booktitle=EuroSys,
  year={2025}
}

@inproceedings{zhao2025swift,
  title={{SWIFT}: A Scalable Lightweight Infrastructure for Fine-Tuning},
  author={Zhao, Yuze and Huang, Jintao and Hu, Jinghan and Wang, Xingjun and Mao, Yunlin and Zhang, Daoze and Jiang, Zeyinzi and Wu, Zhikai and Ai, Baole and Wang, Ang and Zhou, Wenmeng and Chen, Yingda},
  booktitle=AAAI,
  year={2025}
}

@inproceedings{zellers2019vcr,
  title={From Recognition to Cognition: Visual Commonsense Reasoning},
  author={Zellers, Rowan and Bisk, Yonatan and Farhadi, Ali and Choi, Yejin},
  booktitle=CVPR,
  pages={6720--6731},
  year={2019}
}

@inproceedings{wang2026traceable,
  title={Traceable Evidence Enhanced Visual Grounded Reasoning: Evaluation and Method},
  author={Wang, Haochen and Li, Xiangtai and Huang, Zilong and Wang, Anran and Wang, Jiacong and Zhang, Tao and Bai, Sule and Kang, Zijian and Feng, Jiashi and Wang, Zhuochen and others},
  booktitle=ICLR,
  year={2026}
}

@inproceedings{wang2026vgr,
  title={{VGR}: Visual Grounded Reasoning},
  author={Wang, Jiacong and Kang, Zijian and Wang, Haochen and Liang, Xiao and Wang, Ya and Li, Jiawen and Wu, Bohong and Ran, Jiao and Jiang, Haiyong and Feng, Chao and others},
  booktitle=ICLR,
  year={2026}
}

@misc{zhang2026generalized,
  title={Generalized {CycleGRPO} for Fine-Grained Multimodal Understanding and Grounding},
  author={Zhang, Xin and Wang, Haochen and Lin, Beibei and Zhang, Zhaoxiang and Tan, Robby T. and Li, Jason and Tao, Dacheng},
  year={2026},
  note={arXiv:2610.29552}
}

@misc{yuan2025pixelrefer,
  title={{PixelRefer}: A Unified Framework for Spatio-Temporal Object Referring with Arbitrary Granularity},
  author={Yuan, Yuqian and Zhang, Wenqiao and Li, Xin and Wang, Shihao and Li, Kehan and Li, Wentong and Xiao, Jun and Zhang, Lei and Ooi, Beng Chin},
  year={2025},
  note={arXiv:2510.23603}
}

@article{yuan2025sa2va,
  title={{Sa2VA}: Marrying {SAM2} with {MLLM} for Dense Grounded Understanding of Images and Videos},
  author={Yuan, Haobo and Li, Xiangtai and Zhang, Tao and Sun, Yueyi and Huang, Zilong and Xu, Shilin and Ji, Shunping and Tong, Yunhai and Qi, Lu and Feng, Jiashi and Yang, Ming-Hsuan},
  journal=PAMI,
  year={2026}
}

@inproceedings{duan2024vlmevalkit,
  title={{VLMEvalKit}: An Open-Source Toolkit for Evaluating Large Multi-Modality Models},
  author={Duan, Haodong and Yang, Junming and Qiao, Yuxuan and Fang, Xinyu and Chen, Lin and Liu, Yuan and Dong, Xiaoyi and Zang, Yuhang and Zhang, Pan and Wang, Jiaqi and others},
  booktitle=ACMMM,
  pages={11198--11201},
  year={2024}
}

@inproceedings{liu2023mmbench,
  title={{MMBench}: Is Your Multi-Modal Model an All-Around Player?},
  author={Liu, Yuan and Duan, Haodong and Zhang, Yuanhan and Li, Bo and Zhang, Songyang and Zhao, Wangbo and Yuan, Yike and Wang, Jiaqi and He, Conghui and Liu, Ziwei and others},
  booktitle=ECCV,
  year={2024}
}

@inproceedings{chen2024mmstar,
  title={Are We on the Right Way for Evaluating Large Vision-Language Models?},
  author={Chen, Lin and Li, Jinsong and Dong, Xiaoyi and Zhang, Pan and Zang, Yuhang and Chen, Zehui and Duan, Haodong and Wang, Jiaqi and Qiao, Yu and Lin, Dahua and others},
  booktitle=NeurIPS,
  year={2024}
}

@inproceedings{yue2024mmmu,
  title={{MMMU}: A Massive Multi-Discipline Multimodal Understanding and Reasoning Benchmark for Expert {AGI}},
  author={Yue, Xiang and Ni, Yuansheng and Zhang, Kai and Zheng, Tianyu and Liu, Ruoqi and Zhang, Ge and Stevens, Samuel and Jiang, Dongfu and Ren, Weiming and Sun, Yuxuan and others},
  booktitle=CVPR,
  pages={9556--9567},
  year={2024}
}

@article{liu2023ocrbench,
  title={{OCRBench}: On the Hidden Mystery of {OCR} in Large Multimodal Models},
  author={Liu, Yuliang and Li, Zhang and Yang, Biao and Li, Chunyuan and Yin, Xucheng and Liu, Cheng-Lin and Jin, Lianwen and Bai, Xiang},
  journal=SCIS,
  volume={67},
  number={12},
  pages={220102},
  year={2024}
}

@inproceedings{kembhavi2016ai2d,
  title={A Diagram Is Worth a Dozen Images},
  author={Kembhavi, Aniruddha and Salvato, Mike and Kolve, Eric and Seo, Minjoon and Hajishirzi, Hannaneh and Farhadi, Ali},
  booktitle=ECCV,
  pages={235--251},
  year={2016}
}

@inproceedings{masry2022chartqa,
  title={{ChartQA}: A Benchmark for Question Answering about Charts with Visual and Logical Reasoning},
  author={Masry, Ahmed and Long, Do Xuan and Tan, Jia Qing and Joty, Shafiq and Hoque, Enamul},
  booktitle=ACLFindings,
  pages={2263--2279},
  year={2022}
}

@inproceedings{mathew2021docvqa,
  title={{DocVQA}: A Dataset for {VQA} on Document Images},
  author={Mathew, Minesh and Karatzas, Dimosthenis and Jawahar, C. V.},
  booktitle=WACV,
  pages={2200--2209},
  year={2021}
}

@inproceedings{guan2024hallusionbench,
  title={{HallusionBench}: An Advanced Diagnostic Suite for Entangled Language Hallucination and Visual Illusion in Large Vision-Language Models},
  author={Guan, Tianrui and Liu, Fuxiao and Wu, Xiyang and Xian, Ruiqi and Li, Zongxia and Liu, Xiaoyu and Wang, Xijun and Chen, Lichang and Huang, Furong and Yacoob, Yaser and others},
  booktitle=CVPR,
  pages={14375--14385},
  year={2024}
}

@inproceedings{li2023pope,
  title={Evaluating Object Hallucination in Large Vision-Language Models},
  author={Li, Yifan and Du, Yifan and Zhou, Kun and Wang, Jinpeng and Zhao, Wayne Xin and Wen, Ji-Rong},
  booktitle=EMNLP,
  pages={292--305},
  year={2023}
}

@inproceedings{lu2023mathvista,
  title={{MathVista}: Evaluating Mathematical Reasoning of Foundation Models in Visual Contexts},
  author={Lu, Pan and Bansal, Hritik and Xia, Tony and Liu, Jiacheng and Li, Chunyuan and Hajishirzi, Hannaneh and Cheng, Hao and Chang, Kai-Wei and Galley, Michel and Gao, Jianfeng},
  booktitle=ICLR,
  year={2024}
}

@misc{xai2024realworldqa,
  title={{Grok-1.5} Vision Preview and {RealWorldQA}},
  author={{xAI}},
  howpublished={Technical Blog},
  year={2024}
}

@article{vapnik2009new,
  title={A New Learning Paradigm: Learning Using Privileged Information},
  author={Vapnik, Vladimir and Vashist, Akshay},
  journal=NeuralNetw,
  volume={22},
  number={5--6},
  pages={544--557},
  year={2009}
}

@inproceedings{lopezpaz2016unifying,
  title={Unifying Distillation and Privileged Information},
  author={Lopez-Paz, David and Bottou, L{\'e}on and Sch{\"o}lkopf, Bernhard and Vapnik, Vladimir},
  booktitle=ICLR,
  year={2016}
}

@misc{cho2025perceptionlm,
  title={{PerceptionLM}: Open-Access Data and Models for Detailed Visual Understanding},
  author={Cho, Jang Hyun and Madotto, Andrea and Mavroudi, Effrosyni and Afouras, Triantafyllos and Nagarajan, Tushar and Maaz, Muhammad and Song, Yale and Ma, Tengyu and Hu, Shuming and Jain, Suyog and others},
  year={2025},
  note={arXiv:2504.13180}
}

\clearpage
\beginappendix
\suppressfloats[t]
\section{Overview of the Appendix}
\label{app:overview}

This appendix complements the main paper with implementation details, additional quantitative measurements, and extended qualitative analyses.
Appendix~\ref{app:audit_details} details the Multi-View Caption Filtering pipeline used to purify large-scale regional caption corpora for GAR-v2 and its 400-sample blind human verification.
Appendix~\ref{app:train_hparams} summarizes training hyperparameters for GAR-v2 and GAR-Lite.
Appendix~\ref{app:infer_efficiency} provides extended offline inference efficiency statistics under HF Transformers and vLLM.
Appendix~\ref{app:conf_ferret} archives the conference-version Ferret-Bench and MDVP-Bench results reported under the earlier GPT-4o judge.
Appendix~\ref{app:more_qual_good} presents additional qualitative panels on caption filtering, GAR-Bench, DLC-Bench, and general multimodal retention beyond the main-paper figures.
Appendix~\ref{app:more_qual_fail} diagnoses confirmed failure cases of GAR-v2 and GAR-Lite under occlusion and dense multi-region prompting alongside geometric bottleneck measurements and concrete directions for future work.

\section{Details of Multi-View Caption Filtering}
\label{app:audit_details}

\noindent\textbf{Multi-View Input Construction.}
To filter large-scale automated regional caption corpora, namely Describe-Anything-1.5M~\cite{lian2025describe} and Fine-Grained Dataset-456K~\cite{wang2026gar}, without losing human-verified category priors or introducing stylistic drift from text rewriting, we build a three-image visual input for each candidate annotation.
This input combines the uncropped full image $\mathbf{I}$ for global scene context, a tight bounding-box crop $\operatorname{Crop}(\mathbf{I}, b_i)$ around the target region, and a crop-aligned binary mask $\mathbf{M}_i$ with white foreground pixels on a black background.
We recover the reference object category by matching image identifiers and RLE mask annotations back to the source segmentation metadata.

\begin{table}[h!]
    \centering\footnotesize
    \caption{
    Prompt template for Multi-View Caption Filtering using Qwen3.5-27B.
    }
    \label{tab:audit_prompt}
    \begin{tabular}{@{}p{0.96\textwidth}@{}}
    \toprule[0.15em]
    \textbf{System / User Prompt for Qwen3.5-27B Caption Filter} \\
    \midrule
    \texttt{Inputs:} \\
    \texttt{1. full image, for context only} \\
    \texttt{2. close crop around one target} \\
    \texttt{3. binary mask aligned with the crop; white pixels are the target, black pixels are not} \\[3pt]
    \texttt{Reference category: \{category\}} \\
    \texttt{\{aliases\}} \\
    \texttt{Existing caption: \{caption\}} \\[3pt]
    \texttt{Audit the existing caption. Do not rewrite it.} \\
    \texttt{Judge only what the white mask covers.} \\
    \texttt{Return JSON only, with exactly these fields:} \\
    \texttt{\{} \\
    \texttt{~~"category\_verdict": "correct" | "wrong" | "uncertain",} \\
    \texttt{~~"caption\_verdict": "pass" | "leak" | "wrong" | "uncertain",} \\
    \texttt{~~"issues": ["external\_object", "external\_scene", "wrong\_category", "unsupported\_attribute", "unreadable\_text", "too\_small\_or\_unclear"],} \\
    \texttt{~~"reason": "one short sentence"} \\
    \texttt{\}} \\
    \texttt{category\_verdict is whether the reference category matches the masked target.} \\
    \texttt{caption\_verdict pass means the caption is factually supported and does not describe things outside the mask.} \\
    \texttt{Use leak for true target facts mixed with outside objects, people, supports, or scene.} \\
    \texttt{Use wrong when the caption describes the wrong target or contains a clear false attribute.} \\
    \texttt{Use an empty issues list when there is no problem.} \\
    \bottomrule[0.15em]
    \end{tabular}
\end{table}

\noindent\textbf{Filtering Prompt and Criteria.}
Tab.~\ref{tab:audit_prompt} presents the prompt template used by Qwen3.5-27B under greedy decoding at temperature $0.0$.
A sample is retained only when \texttt{category\_verdict == "correct"} and \texttt{caption\_verdict == "pass"} hold simultaneously.
On DAM, this criterion rejects 40.8\% of the raw corpus, removing 594,832 of 1,456,787 samples: 25.0\% mask-external leakage, 9.8\% unsupported or wrong attributes, 5.9\% category misidentification, and under 0.2\% uncertain or unreadable cases.
On Fine-Grained Dataset-456K, it rejects 34.1\%, removing 144,974 of 424,508 samples: 20.4\% leakage, 7.4\% category misidentification, 6.3\% wrong attributes, and under 0.1\% uncertain cases.
Together, these two filtered subsets yield 1,141,489 retained detailed captions.

\noindent\textbf{Blind Human Audit of the Caption Filter.}
To measure filter reliability directly and separate the rejection rate from true defect prevalence, we conduct a stratified blind human audit on DAM.
From the 1,454,169 DAM instances with valid verdicts after excluding 2,618 invalid cases, 861,955 are retained with weight $w_{\text{keep}}{=}0.593$ and 592,214 are rejected with weight $w_{\text{rej}}{=}0.407$.
We uniformly sample 200 retained and 200 rejected instances ($N{=}400$), shuffle all 400 samples with filter decisions hidden, and inspect each case using the full image, tight crop, mask overlay, and crop-aligned mask.
Annotators follow a three-tier rubric: \emph{clean} for accurate and mask-faithful captions, \emph{minor imperfection} for slight ambiguity or omission without hallucination, and \emph{major defect} for wrong categories, mask-external leakage, or false attributes.
Among the 200 retained samples, human review finds 132 clean (66.0\%), 35 minor (17.5\%), and 33 major (16.5\%); among the 200 rejected samples, it finds 71 clean (35.5\%), 36 minor (18.0\%), and 93 major (46.5\%).
Tab.~\ref{tab:audit_human_eval} reports the resulting population-weighted metrics alongside cross-family MLLM verification on the same 400 blind cases using Gemini 3.8 Flash~\cite{gemini38flash} and GPT-5.5~\cite{gpt55}.
Under 95\% bootstrap CIs over 10,000 stratified resamples, the filter achieves 65.4\% [60.6, 70.0] weighted accuracy and 64.5\% [58.0, 71.0] rejection precision under the strict criterion, raising the clean rate from 53.6\% to 66.0\% ($+12.4\%$).
On major defects, it reaches 65.9\% [58.5, 73.9] weighted recall, raising the major-defect-free rate from 71.3\% to 83.5\% ($+12.2\%$).
Both cross-family models agree closely with human review at 70.5\%--71.5\% strict agreement and 77.5\%--80.5\% major-defect agreement, with Cohen's $\kappa$ up to 0.534.
Overall, Multi-View Caption Filtering acts as a conservative, high-recall quality filter.
It consistently improves corpus purity while over-rejecting roughly one-third of clean instances.

\begin{table}[!t]
    \centering\small
    \caption{
    Stratified blind verification of Multi-View Caption Filtering on DAM ($N{=}400$: 200 retained, 200 rejected; re-weighted by population strata $w_{\text{keep}}{=}0.593$, $w_{\text{rej}}{=}0.407$).
    \textit{Purity} reports estimated pre-filter $\to$ retained clean (Strict) or major-defect-free (Major) rate (\%); \textit{IAA} reports agreement (\%) with human blind labels.
    }
    \label{tab:audit_human_eval}
    \setlength{\tabcolsep}{4.5pt}
    \fitwidth{
    \begin{tabular}{l l ccccc c c}
    \toprule[0.15em]
    \textbf{Criterion} & \textbf{Verifier} & \textbf{Acc.} & \textbf{Prec.} & \textbf{Rec.} & \textbf{F1} & \textbf{Purity (Raw$\rightarrow$Ret.)} & \textbf{Gain} & \textbf{IAA} \\
    \midrule
    \multirow{3}{*}{Strict} & Human (blind) & 65.4 & 64.5 & 56.6 & 60.3 & 53.6 $\rightarrow$ 66.0 & $+12.4$ & -- \\
    & Gemini 3.8 Flash~\cite{gemini38flash} & 70.5 & 62.5 & 64.2 & 63.3 & 60.3 $\rightarrow$ 76.0 & $+15.7$ & 70.5 \\
    & GPT-5.5~\cite{gpt55} & 71.5 & 60.5 & 66.4 & 63.3 & 62.9 $\rightarrow$ 79.0 & $+16.1$ & 71.5 \\
    \midrule
    \multirow{3}{*}{Major} & Human (blind) & 68.4 & 46.5 & 65.9 & 54.5 & 71.3 $\rightarrow$ 83.5 & $+12.2$ & -- \\
    & Gemini 3.8 Flash~\cite{gemini38flash} & 72.5 & 53.5 & 71.7 & 61.3 & 69.6 $\rightarrow$ 85.5 & $+15.9$ & 77.5 \\
    & GPT-5.5~\cite{gpt55} & 70.6 & 44.5 & 72.7 & 55.2 & 75.1 $\rightarrow$ 88.5 & $+13.4$ & 80.5 \\
    \bottomrule[0.15em]
    \end{tabular}}
\end{table}

\section{Training Hyperparameters}
\label{app:train_hparams}
\label{app:more_quant}

Tab.~\ref{tab:train_hparams} consolidates the optimization settings used for GAR-v2 SFT and for the two-stage GAR-Lite recipe of teacher cold-start SFT followed by dual-teacher on-policy distillation.
Unless noted otherwise, all models are initialized from the corresponding Qwen3.5 backbone and trained in \texttt{bf16}.

\begin{table}[!t]
    \centering\small
    \caption{
    Training hyperparameters for GAR-v2 full-parameter SFT and GAR-Lite cold-start SFT / dual-teacher OPD.
    }
    \label{tab:train_hparams}
    \setlength{\tabcolsep}{6.0pt}
    \fitwidth{
    \begin{tabular}{l ll}
    \toprule[0.15em]
    \textbf{Setting} & \textbf{GAR-v2 SFT} & \textbf{GAR-Lite Cold-Start / OPD} \\
    \midrule
    Objective & Next-token CE & Offline CE $\rightarrow$ Top-$K$ forward KL \\
    Optimizer & AdamW & AdamW \\
    Peak learning rate & $2\times 10^{-5}$ & $1\times 10^{-5}$ / $3\times 10^{-7}$ \\
    Schedule & Cosine, 3\% warm-up & Cosine, 3\% warm-up \\
    Epochs & 1 & 1 / 1 \\
    Global batch size & $256$ & $128$ (2B), $256$ (4B/9B) / $24$ ($16$ reg.\ + $8$ gen.) \\
    Max sequence length & $16{,}384$ & $16{,}384$ \\
    Max response length & -- & -- / $512$ \\
    Rollout sampling (OPD) & -- & Temperature $1.0$ \\
    KL truncation (OPD) & -- & Top-$K{=}1024$ \\
    Teacher pairing & -- & Size-matched GAR-v2 \& Qwen3.5 (2B / 4B / 9B) \\
    Precision / sharding & \texttt{bf16}, ZeRO-2 & \texttt{bf16}, FSDP2 actor \\
    Visual token cap & $4{,}352$ / image & Native Qwen3.5 dynamic resolution \\
    Region tokens / protocol & $16\times 16$ RoI-Align & 50/50 bbox-only / bbox$+$crop mix \\
    Training samples & 2.00M & $89{,}081$ offline / $90{,}000$ prompts \\
    OPD steps (2B / 4B / 9B) & -- & $3{,}750$ (after $696$ / $348$ / $348$ cold-start steps) \\
    \bottomrule[0.15em]
    \end{tabular}}
\end{table}

\section{Offline Inference Efficiency Breakdown}
\label{app:infer_efficiency}

\begin{table}[!t]
    \centering\small
    \caption{
    Extended offline inference breakdown on 1,000 DAM regional captioning requests on a single NVIDIA H100 GPU (mean $\pm$ SD over 3 runs; \texttt{bf16}, greedy decoding, max 256 new tokens).
    $^{*}$HF CPU preparation is measured once and shared across 3 runs; peak PyTorch allocation for vLLM includes pre-allocated KV cache (\texttt{gpu\_memory\_utilization=0.9}) and does not reflect minimum memory requirement.
    }
    \label{tab:vllm_offline_ext}
    \setlength{\tabcolsep}{4.0pt}
    \fitwidth{
    \begin{tabular}{l l c c c c c}
    \toprule[0.15em]
    \textbf{Model} & \textbf{Backend} & \textbf{Model Exec.\ (s)} & \textbf{CPU Prep.\ (s)} & \textbf{Peak Alloc.\ (GiB)} & \textbf{Avg.\ In Tok.} & \textbf{Avg.\ Out Tok.} \\
    \midrule
    GAR-v2-2B & HF ($\text{BS}=1$) & $1451.86 \pm 1.70$ & $266.56^{*}$ & $5.10$ & $2397.5$ & $53.6$ \\
    GAR-v2-2B & HF ($\text{BS}=16$) & $310.31 \pm 0.60$ & $245.39^{*}$ & $11.27$ & $2397.5$ & $53.8$ \\
    GAR-v2-2B & vLLM Plugin & $56.15 \pm 0.35$ & $154.86 \pm 5.84$ & $70.73$ & $2397.5$ & $52.9$ \\
    GAR-Lite-2B & Native vLLM & $57.52 \pm 1.82$ & $157.23 \pm 1.68$ & $70.75$ & $2485.5$ & $55.6$ \\
    \midrule
    GAR-v2-4B & HF ($\text{BS}=16$) & $419.36 \pm 0.53$ & $311.56^{*}$ & $21.45$ & $2397.5$ & $52.9$ \\
    GAR-v2-4B & vLLM Plugin & $75.29 \pm 0.10$ & $149.13 \pm 3.11$ & $69.87$ & $2397.5$ & $52.7$ \\
    GAR-Lite-4B & Native vLLM & $79.86 \pm 2.01$ & $155.91 \pm 5.35$ & $70.03$ & $2485.5$ & $53.3$ \\
    \midrule
    GAR-v2-9B & HF ($\text{BS}=16$) & $502.98 \pm 0.67$ & $250.63^{*}$ & $31.64$ & $2397.5$ & $53.2$ \\
    GAR-v2-9B & vLLM Plugin & $114.47 \pm 0.17$ & $149.37 \pm 2.49$ & $69.65$ & $2397.5$ & $52.9$ \\
    GAR-Lite-9B & Native vLLM & $120.70 \pm 1.98$ & $157.84 \pm 2.36$ & $69.78$ & $2485.5$ & $53.4$ \\
    \bottomrule[0.15em]
    \end{tabular}}
\end{table}

\begin{table}[!t]
    \centering\small
    \caption{
    Per-request execution latency statistics under offline continuous batching in vLLM on a single NVIDIA H100 GPU (aggregated across 3 runs $\times$ 1,000 requests $=$ 3,000 observations per setting; measured from each request's first scheduled timestamp to completion).
    }
    \label{tab:vllm_offline_lat}
    \setlength{\tabcolsep}{5.0pt}
    \fitwidth{
    \begin{tabular}{l l c c c c}
    \toprule[0.15em]
    \textbf{Model} & \textbf{Backend} & \textbf{Mean TTFT (s)} & \textbf{Mean TPOT (ms/tok)} & \textbf{Mean Exec.\ Lat.\ (s)} & \textbf{P95 Exec.\ Lat.\ (s)} \\
    \midrule
    GAR-v2-2B & vLLM Plugin & $4.723$ & $177.18$ & $13.746$ & $22.751$ \\
    GAR-Lite-2B & Native vLLM & $4.568$ & $177.09$ & $14.093$ & $24.036$ \\
    \midrule
    GAR-v2-4B & vLLM Plugin & $6.454$ & $237.50$ & $18.490$ & $30.481$ \\
    GAR-Lite-4B & Native vLLM & $6.651$ & $250.57$ & $19.523$ & $32.408$ \\
    \midrule
    GAR-v2-9B & vLLM Plugin & $9.609$ & $363.50$ & $28.125$ & $45.860$ \\
    GAR-Lite-9B & Native vLLM & $10.172$ & $377.08$ & $29.566$ & $49.146$ \\
    \bottomrule[0.15em]
    \end{tabular}}
\end{table}

\noindent\textbf{Detailed Offline Inference Breakdown and Batch Scheduling Statistics.}
Tabs.~\ref{tab:vllm_offline_ext} and~\ref{tab:vllm_offline_lat} report the extended execution breakdown and per-request scheduling statistics for Tab.~\ref{tab:vllm_main}.
To isolate model execution from synchronous host-side image and mask decoding, vLLM pauses the scheduler while preparing and enqueueing all 1,000 requests on CPU.
It then measures model execution from the first scheduled timestamp to the final generated token, covering H2D transfer, vision encoding, mask or RoI replay, prefill, decoding, and engine scheduling with vision caching cleared between runs.
In Tab.~\ref{tab:vllm_offline_lat}, per-request TTFT, TPOT, and execution latency reflect saturated offline batch execution under continuous batching with \texttt{max\_num\_batched\_tokens=16384}, rather than single-stream online interactive latency.
Across all evaluated settings, GAR-v2 via our lightweight vLLM plugin and GAR-Lite via standard vLLM with bbox$+$crop inputs produce zero empty or failed outputs and deterministic token sequences across repeated runs.

\section{Conference-Version Ferret-Bench and MDVP-Bench Results}
\label{app:conf_ferret}

For completeness and backward reference to our ICLR 2026 conference paper~\cite{wang2026gar}, Tab.~\ref{tab:ferret_conf} archives the original zero-shot Ferret-Bench and MDVP-Bench results under the earlier GPT-4o judge.
That protocol replaced the deprecated GPT-4V judge in~\cite{wang2026gar}.
Because LLM judge versions shift absolute score scales substantially, these numbers are not directly comparable with the unified GPT-5-mini re-evaluation in Tab.~\ref{tab:ferret} of the main paper.
For instance, GAR-v1-8B scores 178.6 on MDVP-Natural under GPT-4o versus 107.1 under GPT-5-mini.

\begin{table}[!t]
    \centering\small
    \caption{
    Conference-version results on Ferret-Bench and MDVP-Bench reproduced from~\cite{wang2026gar} under the earlier GPT-4o judge (not directly comparable with the unified GPT-5-mini re-evaluation in Tab.~\ref{tab:ferret}).
    Bold and underlined numbers denote the best and second-best results, respectively.
    }
    \label{tab:ferret_conf}
    \setlength{\tabcolsep}{5.0pt}
    \fitwidth{
    \begin{tabular}{l c cccc}
    \toprule[0.15em]
    \multirow{2}{*}{\textbf{Method}} & \textbf{Ferret-Bench} & \multicolumn{4}{c}{\textbf{MDVP-Bench}} \\
    \cmidrule(lr){2-2}
    \cmidrule(lr){3-6}
    & \textbf{Refer. Desc.} & \textbf{Natural} & \textbf{OCR} & \textbf{Multi-Panel} & \textbf{Screenshot} \\
    \midrule
    Osprey-7B~\cite{yuan2024osprey} & -- & 107.7 & 99.4 & 70.0 & 81.3 \\
    PAM-3B~\cite{lin2025perceive}    & 52.2 & 71.4 & 94.3 & 86.8 & 84.5 \\
    DAM-3B~\cite{lian2025describe}    & 55.0 & 87.0 & 127.7 & 79.4 & 76.4 \\
    GAR-v1-1B~\cite{wang2026gar}    & \underline{56.0} & \underline{152.6} & \textbf{149.6} & \underline{103.7} & \underline{115.3} \\
    GAR-v1-8B~\cite{wang2026gar}    & \textbf{64.8} & \textbf{178.6} & \underline{149.1} & \textbf{117.2} & \textbf{123.0} \\
    \bottomrule[0.15em]
    \end{tabular}}
\end{table}

\section{Additional Qualitative Comparisons}
\label{app:more_qual_good}

\begin{figure}[!t]
    \centering
    \includegraphics[width=\figWide]{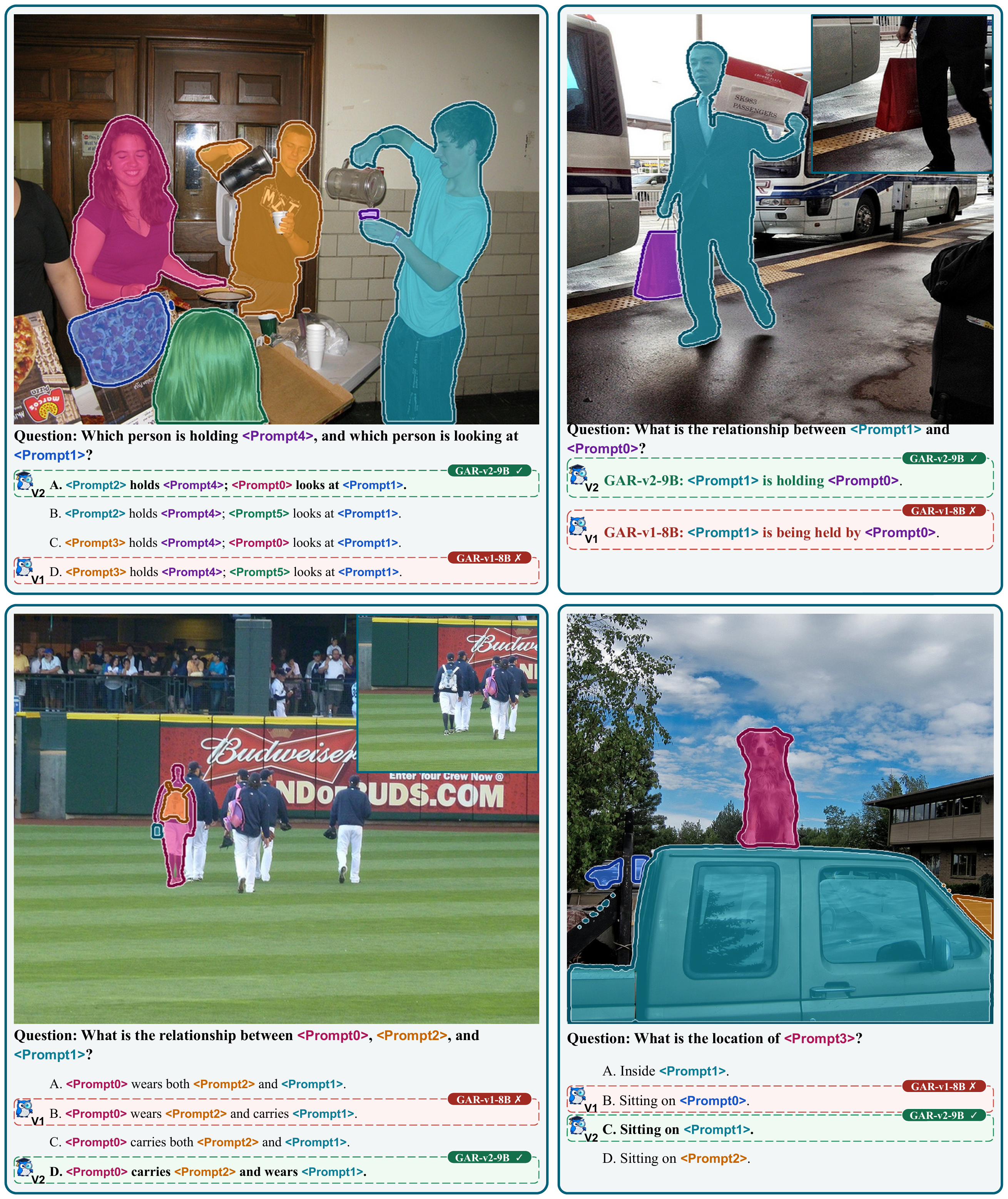}
    \caption{
    \textbf{Additional multi-prompt relational reasoning cases on GAR-Bench} (two rows $\times$ two examples).
    Compared with the main-paper figures, these examples emphasize denser region sets and cross-prompt attribute binding.
    }
    \label{fig:app_qual_gar_more}
\end{figure}

\begin{figure}[!t]
    \centering
    \includegraphics[width=\figWide]{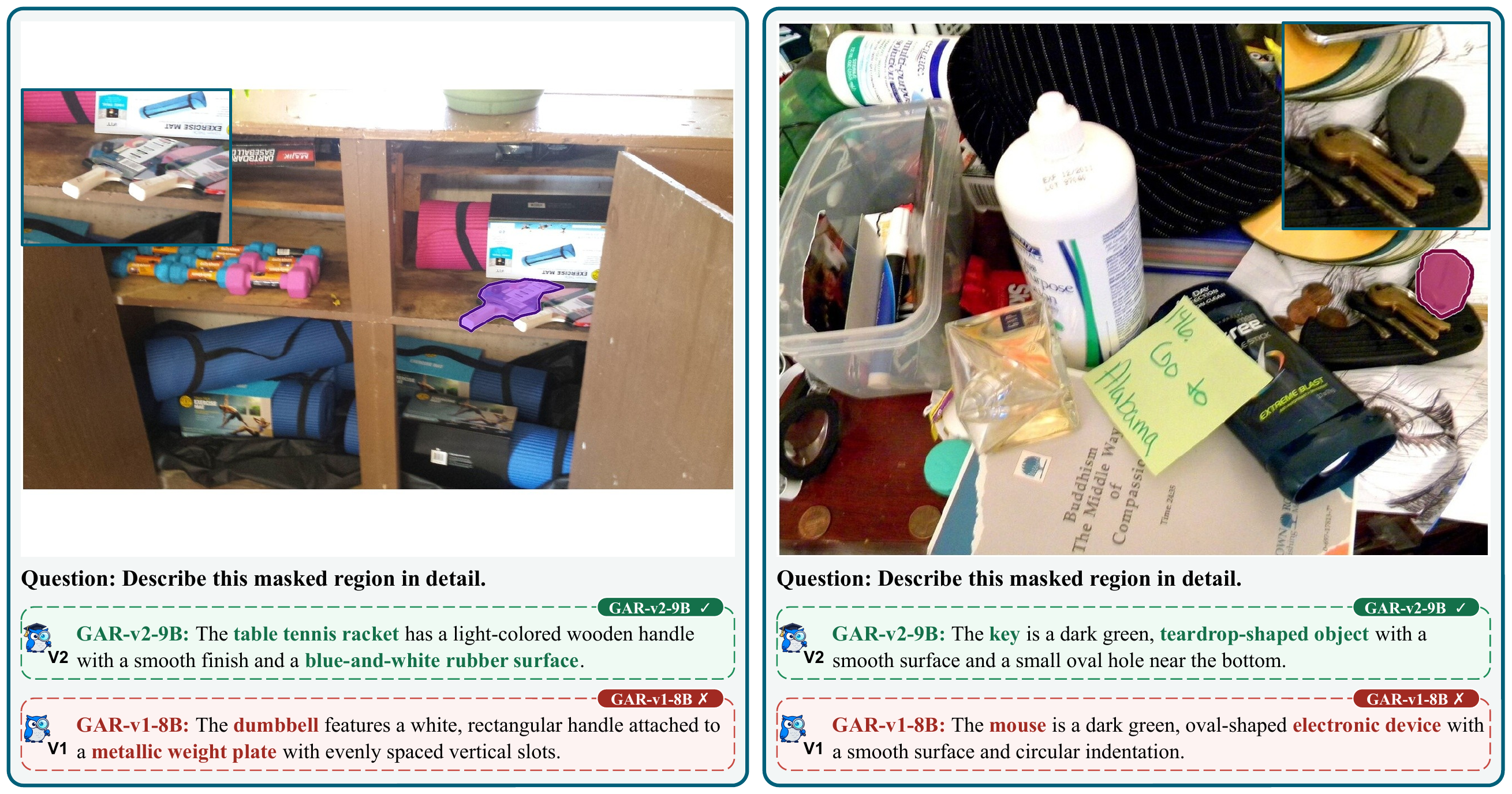}
    \caption{
    \textbf{Additional qualitative comparisons on DLC-Bench} (one row $\times$ two examples).
    Left: table-tennis racket vs.\ dumbbell confusion in cluttered shelves.
    Right: small key vs.\ mouse confusion on a crowded desktop.
    Green highlights accurate recognition; red denotes category errors in GAR-v1.
    }
    \label{fig:app_qual_dlc}
    \vspace{1.2em}
    \includegraphics[width=\figWide]{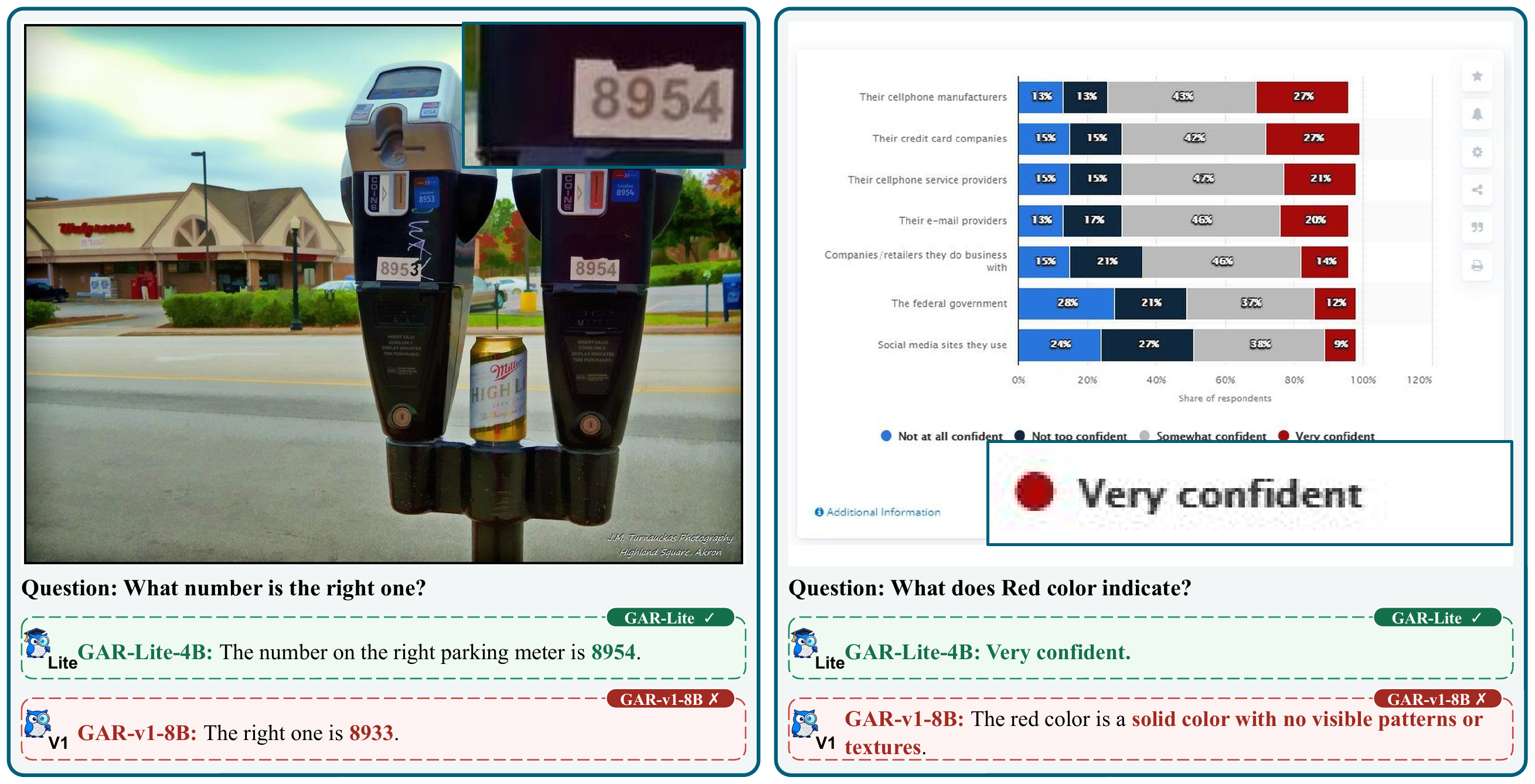}
    \caption{
    \textbf{Additional general multimodal cases} (one row $\times$ two examples).
    GAR-Lite retains OCR/chart reading ability where the region-specialized GAR-v1 baseline fails, illustrating that dual-teacher OPD preserves general competence.
    }
    \label{fig:app_qual_general}
\end{figure}

Beyond the main-paper figures, we provide compact full-width qualitative panels at the end of the appendix with two examples per row.
Fig.~\ref{fig:app_caption_filter} shows additional Multi-View Caption Filtering examples, and Fig.~\ref{fig:app_qual_gar_more} adds multi-prompt relational cases on GAR-Bench.
Fig.~\ref{fig:app_qual_dlc} compares single-region detailed captions on DLC-Bench, and Fig.~\ref{fig:app_qual_general} compares GAR-Lite with GAR-v1 on general multimodal retention.

\section{Failure Cases, Limitations, and Future Work}
\label{app:more_qual_fail}

\begin{figure}[!t]
    \centering
    \includegraphics[width=\figWide]{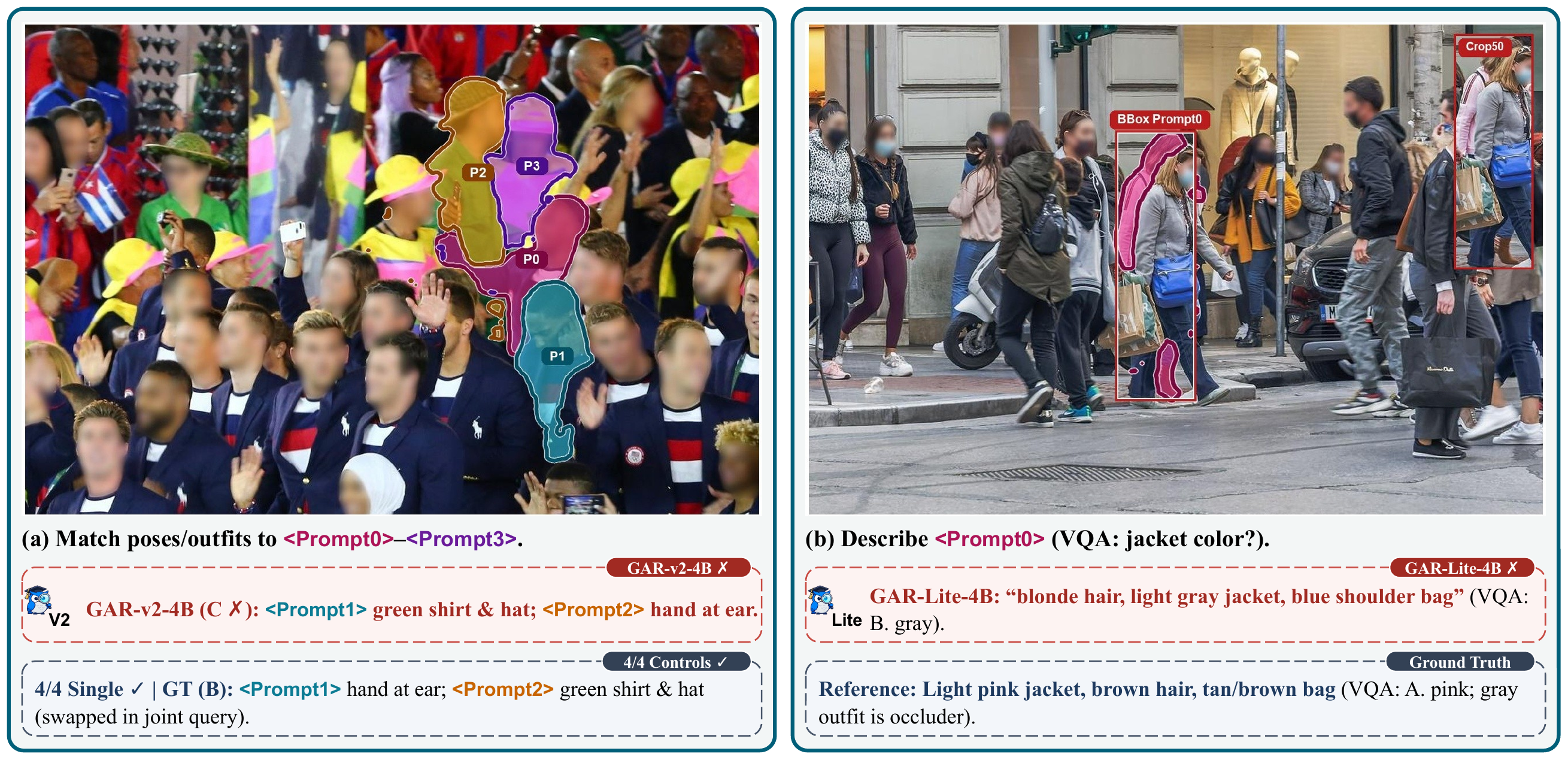}
    \caption{
    \textbf{Confirmed failure cases of GAR-v2 and GAR-Lite under dense prompting and occlusion.}
    (a)~GAR-v2-4B passes all $4/4$ single-region control probes but swaps \texttt{<Prompt1>} and \texttt{<Prompt2>} when queried jointly.
    (b)~GAR-Lite-4B with bbox$+$crop inputs describes the foreground pedestrian's blonde hair, gray jacket, and blue bag instead of the occluded target's pink jacket and brown bag.
    }
    \label{fig:app_fail_cases}
\end{figure}

\noindent\textbf{Failure Diagnosis.}
To analyze model errors under severe occlusion and dense prompting, we evaluate GAR-v2-4B and GAR-Lite-4B on 14 crowded and occluded scenes with 58 controlled diagnostic queries.
Testing GAR-v2-4B alongside GAR-Lite-4B under both bbox-only and bbox$+$crop inputs yields 174 predictions in total.
After excluding 3 queries with reference ambiguity, 47 QA probes and 8 detailed caption probes remain.
On these unambiguous probes, GAR-v2-4B reaches 44/47 on QA and 8/8 supported captions.
Under bbox-only inputs, GAR-Lite-4B achieves 37/47 on QA and 3/8 supported captions with 4 contradictions; under bbox$+$crop inputs, it improves to 38/47 on QA and 5/8 supported captions with 2 contradictions.
Together with a geometric analysis of 12 crowded SA-1B scenes across three stress regimes in Tab.~\ref{tab:failure_geometry}, these results reveal two primary failure modes illustrated in Fig.~\ref{fig:app_fail_cases}.

\noindent\textbf{Multi-Region Index Swapping.}
In crowded scenes with interleaved instances, neighboring objects occupy an average of $36.7\%$ of each target bounding box, with box IoU reaching $0.302$ even though pixel masks remain nearly disjoint at IoU $\le 0.033$ (Tab.~\ref{tab:failure_geometry}).
Under such overlap, joint multi-prompt binding remains fragile even when single-region perception succeeds.
In Fig.~\ref{fig:app_fail_cases}(a), GAR-v2-4B answers all four single-region control probes correctly.
However, when queried jointly over \texttt{<Prompt0>}--\texttt{<Prompt3>}, it selects choice~\textit{C} instead of ground truth~\textit{B}, swapping \texttt{<Prompt1>} and \texttt{<Prompt2>}.

\noindent\textbf{Occlusion-Induced Attribute Intrusion.}
Heavy foreground occlusion fragments target masks into $2$--$4$ disconnected components, averaging $3.25$ in the mask fragmentation regime (Tab.~\ref{tab:failure_geometry}).
Across the two occlusion regimes, the visible target covers only $11.1\%$--$25.7\%$ of its enclosing bounding box, while occluding neighbors fill $40.4\%$--$79.1\%$.
Without pixel masks at inference time, tight bbox$+$crop inputs amplify this foreground intrusion for GAR-Lite.
In Fig.~\ref{fig:app_fail_cases}(b), GAR-Lite-4B describes an occluded person wearing a light pink jacket and brown bag as ``\textit{blonde hair, light gray jacket, blue shoulder bag}'' and selects ``\textit{B.\ gray}'' in VQA, inheriting the foreground pedestrian's attributes.
Even for mask-grounded GAR-v2, rectangular $\operatorname{RoIAlign}(\mathbf{F}, \operatorname{BBox}(\mathbf{M}_i))$ pools features across heavy occluders under extreme crowd overlap, causing occasional attribute leakage such as misclassifying a short-haired rear target behind a long-haired foreground person.

\begin{table}[!t]
    \centering\small
    \caption{
    Quantitative geometric breakdown across 12 crowded/occluded SA-1B diagnostic scenes (4 per regime), measuring mask fragmentation, target vs.\ neighbor occupancy in tight bbox crops, and max target--neighbor box IoU vs.\ mask IoU.
    }
    \label{tab:failure_geometry}
    \setlength{\tabcolsep}{4.5pt}
    \fitwidth{
    \begin{tabular}{@{}l c c c c c c@{}}
    \toprule[0.15em]
    \textbf{Failure Regime} & \textbf{\#} & \textbf{Comps.} & \textbf{Target (\%)} & \textbf{Neighbor (\%)} & \textbf{Box IoU} & \textbf{Mask IoU} \\
    \midrule
    Mask Fragmentation & 4 & $3.25$ & $19.1$ {\scriptsize($16.3$--$25.3$)} & $44.7$ {\scriptsize($40.4$--$50.5$)} & $0.582$ & $0.089$ \\
    Tight-Crop Intrusion & 4 & $2.75$ & $19.9$ {\scriptsize($11.1$--$25.7$)} & $58.9$ {\scriptsize($47.2$--$79.1$)} & $0.450$ & $0.011$ \\
    Dense Multi-Box & 4 & $1.75$ & $36.2$ {\scriptsize($29.3$--$43.6$)} & $36.7$ {\scriptsize($29.4$--$47.9$)} & $0.302$ & $0.033$ \\
    \bottomrule[0.15em]
    \end{tabular}}
\end{table}

\noindent\textbf{Limitations and Future Work.}
These failure modes and geometric bottlenecks highlight four concrete directions for future work.
First, replacing rectangular $\operatorname{RoIAlign}(\mathbf{F}, \operatorname{BBox}(\mathbf{M}_i))$ in GAR-v2 with mask-weighted token pooling, connected-component aggregation, and negative-mask suppression inside $b_i$ can prevent dominant occluders from overriding fragmented targets.
Pairing this pooling with uncertainty-aware abstention can further reduce hallucinations under severe occlusion.
Second, for GAR-Lite, pairing bbox$+$crop inputs with lightweight contour cues or a soft foreground mask predictor distilled during OPD can mitigate occluder takeover while preserving native vLLM compatibility.
Third, when crowded prompts cause high box overlap or index swaps despite accurate single-region recognition, augmenting bounding boxes with interior anchor points or ordered region-binding supervision provides a principled disambiguation mechanism.
Finally, extending asymmetric dual-teacher OPD to video object regions with repeated temporal occlusion and streaming interactive pointing remains an open direction toward general-purpose spatiotemporal regional MLLMs.

\clearpage

\begin{figure}[!t]
    \centering
    \includegraphics[width=\figWide]{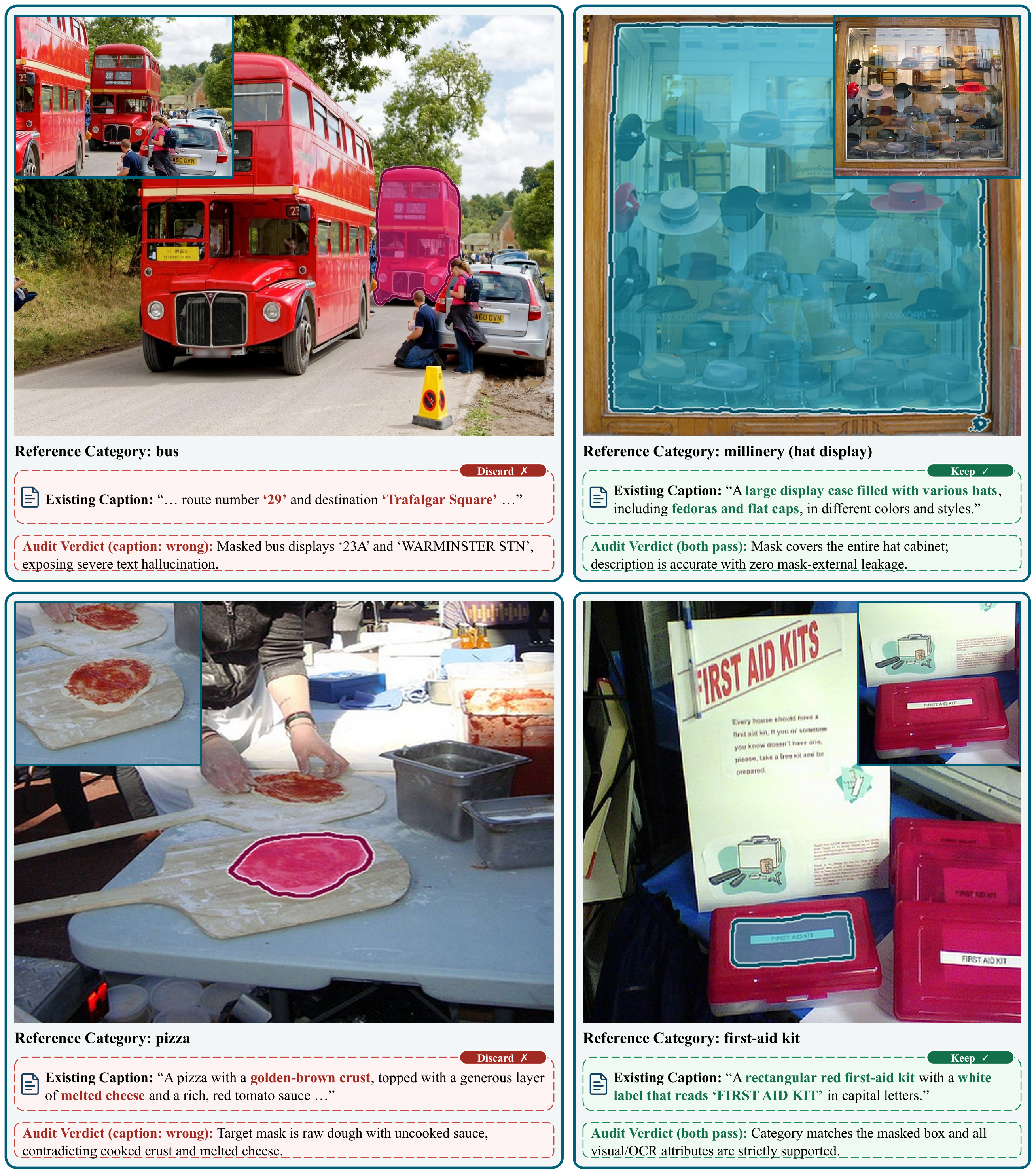}
    \caption{
    \textbf{Caption filtering effect (additional examples).}
    Two rows $\times$ two columns: left column shows discarded bad captions with unsupported attributes or mask-external leakage;
    right column shows mask-faithful captions that pass the dual-condition filter (category correct and caption pass).
    }
    \label{fig:app_caption_filter}
\end{figure}

\end{document}